\documentclass[11pt,letterpaper]{article}
\usepackage[margin=1in]{geometry}
\usepackage[T1]{fontenc}
\usepackage{lmodern}
\usepackage{amsmath,amssymb,amsthm,booktabs,array}
\usepackage{placeins}
\usepackage[round,authoryear]{natbib}
\usepackage{microtype,xurl}
\usepackage{tikz}
\usetikzlibrary{positioning,arrows.meta,calc}
\usepackage[hidelinks]{hyperref}
\newtheorem{proposition}{Proposition}
\newtheorem{theorem}{Theorem}
\newtheorem{corollary}{Corollary}
\theoremstyle{definition}
\newtheorem{algorithm}{Algorithm}
\newcommand{\E}{\mathbb E}
\newcommand{\one}{\mathbf 1}

\title{Who explains the explanations?\\
Correctness, Memory, Shape and Streams}
\author{Sudipto Guha\thanks{Email:\texttt{contactsudiptoguha@gmail.com}}}
\date{}
\begin{document}
\maketitle

\begin{abstract}
Explainability matters most when a decision is about to be acted on. We posit that algorithms that produce a quantity should explain it themselves. In many legacy ML applications, however, third-party explainers fill the gap, often with assumptions and methods that may not fit the context. TreeSHAP gives a concrete case. Its fast implementations integrate over exponentially many subsets with powerful but context-limited numerical methods: fixed quadrature rules, roots of unity, and long products of small probabilities. Each is exact only under conditions, a bounded degree or infinite precision, that are checked on finite benchmarks before use. Fixing parameters on benchmarks leaves correctness a derived, unchecked quantity. Where the computation succeeds, checking it is cheap; the failures likely need different, correct algorithms. Explanations are sought precisely when simple downstream rules have failed and imminent action is considered; benchmark averages do not represent how these algorithms behave in actual use. This issue will be increasingly germane in decentralized, agentic ML.

One-pass streaming algorithms meet the same issue by certifying their own work and replaying under a revised guess. We apply this to tree explanations: each answer carries a bound, a decision is released only when the bound certifies it, and otherwise the query moves to a costlier rung or is returned undecided. Formats, quadrature orders and schedules become rungs, so correctness stays fixed while time and memory vary. We provide space-efficient midpoint recovery for low-resource settings, a subset table for squared loss on forests, and certification on a GPU (Apple Metal). Designed in, certification is not only inexpensive, but also allows for optimization and some of our certified kernels improve the state of the art in several cases.
\end{abstract}

\section{Introduction}
Suppose two machines, $A$ and $B$, share a rack in a data center. Machine
$A$ has failed and $B$ is carrying the remaining load. An autonomous agent
uses an explanation of the rack's anomaly score to decide which machine
to take offline for repair. It compares the contributions of two
temperature readings, one per machine, and dispatches the robot to the
machine whose reading contributes more to the anomaly score. Even if the
original diagnosis was correct, can the explanation software alone change
the robot's destination? The example below uses a measured sign reversal
for one reading and a symmetry argument for the other
(Section~\ref{sec:fixedquadrature}). What if machine~$B$ was
running the robot?

\begin{center}
\begin{tabular}{@{}lrrc@{}}
\toprule
Explanation & Reading $A$ & Reading $B$ & Dispatch \\
\midrule
Exact TreeSHAP & $+0.001416667$ & $-0.001416667$ & $A$ \\
XGBoost 3.4.1 CPU rule & $-0.001469697$ & $+0.001469697$ & $B$ \\
\bottomrule
\end{tabular}
\end{center}
The dispatch is hypothetical and one of the many failures of the scenario is that the inference and explanation are separate. We posit that algorithms should provide their own explanations. Can a third party be trusted to explain an algorithm it treats as an opaque box? But in the presence of multiple legacy derivations in ML, 
ex-post explanations have come to gain currency. 
Fast explanation code is tuned like any other model. Parameters such as
the number of quadrature nodes are fixed against benchmarks and then
frozen, so correctness becomes a derived quantity, established before the
run on other inputs. Explanations are requested precisely when simple
rules have failed, and those queries are not the ones a benchmark average
represents. Section~\ref{sec:prelim} shows three powerful but
context-limited methods failing silently in this way: a fixed quadrature
rule reverses an attribution, a roots-of-unity contraction that is exact
in exact arithmetic loses all digits at 128 features, and path products
underflow to an all-zero explanation that passes the efficiency check.
A prediction can be uncertain and still be worth acting on;
an explanation of such an uncertain prediction is useful information. 
But if the explanation is incorrect or does not match the intended 
starting prediction, then it invites confusion --- an explanation task is not a prediction task.

We propose that at a minimum the explanations certify 
their own applicability.  The organizing idea of this paper is stream strapping
\citep{guha2009streamstrap}. A one-pass streaming algorithm must commit
to a parameter before the data reveal whether it was right; it runs under
a guess, detects when the guess was wrong, and replays under a revised
one, so that correctness never depends on the guess and only the cost
does. Here each computation returns its attributions with a bound, a
decision is released only when every vector within the bound supports
it, and otherwise the query moves to a costlier rung or is returned as
undecided. Arithmetic formats, quadrature orders and evaluation schedules
all become rungs. Correctness is fixed, and the choice among rungs trades
time against memory. Space efficiency, a fundamental aspect of streaming, fits these pieces together.
A rung is worth trying only if it is cheap to replay and the state of its certificate is
small. On the CPU, midpoint recomputation, in the spirit of the
space--time trade-offs of \citet{guha2008spacetime}, recovers the full
explanation in memory linear in the features and depth
(Section~\ref{sec:midpoint}), and it serves as the last rung of the loss
ladder. At the other end of the trade, a table over feature subsets was
5 to $9\times$ as fast as the pair traversal on forests of shallow trees,
at hundreds of megabytes (Section~\ref{sec:forestloss}). On a GPU the
cost that matters is often the readback. \citet{guha2003twosided} kept the
state of a constructive solid geometry sweep in device buffers across
successive graphics passes, so that intermediate images never left the
device. StreamPass applies the same principle to leaf pairs: each slice
of outer leaves folds into device-resident totals together with the
certificate's metadata, and only the final per-query accumulators cross
to the host. On one tree with 128 queries, readback fell from 8.3\,MB to
35\,KB, and the certificate survived a reduction that reorders sums
(Sections~\ref{sec:streampass} and~\ref{sec:loss-pairpass}).

The need grows with the hardware. Accelerators offer 8- and 4-bit
formats, GPUs may flush subnormal numbers without a flag, and the WebGPU
shading language accepts either neighbouring value as a correctly rounded
result. A certificate written against those rules lets a cheap format be
tried without being trusted. On Metal, single precision released all but
100 of 7{,}710 first-order decisions under the hypotheses of
Section~\ref{sec:certificate}, and the remainder fell back to a certified
CPU rung (Section~\ref{sec:firstorder}). A new acceleration format enters as a new rung and the 
overall algorithm is unchanged; we believe that such an extensible design is 
critical to agentic ML. 

Section~\ref{sec:prelim} defines the cover game and its squared-loss
counterpart, and exhibits the three silent failures.
Section~\ref{sec:allocationcompute} gives exact algorithms in small
space: midpoint recovery for leaves and leaf pairs, quadrature and pair
folds for forests, and a table over feature subsets.
Section~\ref{sec:certification} certifies one computation, a priori from
the size of the tree and a posteriori from the masses that occurred, and
extends the certificate to smaller rules, pruned subtrees, the table and
the midpoint rung. Section~\ref{sec:streaming} strings computations into
ladders: StreamStrap over precision, order and schedule, and StreamPass
for device-resident reduction. Sections~\ref{sec:firstorder}
and~\ref{sec:loss} measure first-order attributions and squared loss on
forests, and Section~\ref{sec:discussion} discusses what a new format
needs to enter the ladder.
The code and the scripts that reproduce the
measurements are available \citep{streamshap2026}.

\section{Preliminaries: The Explanation Game}
\label{sec:prelim}
\subsection{The cover-routing game}
\label{sec:coverrouting}
Fix a binary decision tree and a query $x$. Write $r$ for the root, $\mathcal L$ for the leaves, $y_\ell$ for their scalar predictions, and $[M]$ for the features. For an edge $e=(u,v)$ from a split to a child, let $i(e)$ be the split feature, $r_e$ its child cover fraction, and $b_e$ the indicator that the query follows this child. At each split the two cover fractions sum to one, as do the two branch indicators. Unless stated otherwise, assume cover fractions are positive.
With $S\subseteq[M]$ revealed, the probability of reaching $v$ is
\begin{equation}
 m_v(S)=\prod_{e\in[r,v]}
 \bigl(r_e\one\{i(e)\notin S\}+b_e\one\{i(e)\in S\}\bigr),
 \qquad m_r(S)=1.
 \label{eq:maskflow}
\end{equation}
The value of the game is $v_x(S)=\sum_{\ell\in\mathcal L}y_\ell m_\ell(S)$. This is the path-dependent cover game of TreeSHAP \citep{lundberg2018tree,lundberg2020local}. A feature is revealed once for the whole tree. Its decision is reused at every split on that feature. Shapley values measure changes in this specified game. An empirical conditional expectation defines a different game and can be hard to evaluate even with a compact model \citep{vandenbroeck2022tractability}.

\subsection{The multilinear attribution formula}
Reveal each $i$ independently with probability $p_i$. Write
$m_v(\mathbf p)=\E_{\mathbf p}m_v(S)$,
$F(\mathbf p)=\sum_{\ell\in\mathcal L}y_\ell m_\ell(\mathbf p)$.
Owen's formula gives the first-order Shapley allocation
\citep{owen1972multilinear}
\begin{equation}
 \phi_i=\int_0^1\partial_{p_i}F(t\one)\,dt .
 \label{eq:owen}
\end{equation}
The partial derivative is the expected marginal effect of revealing
$i$. A fixed set of $k$ other features receives integrated weight
$\int_0^1t^k(1-t)^{M-1-k}\,dt=k!(M-1-k)!/M!$.
The sum of all contributions is $v_x([M])-v_x(\varnothing)$.
For a constant tree all contributions are zero.

\subsection{Path factors and quadrature}
\label{sec:pathfactors}
For the prefix ending at $v$, let $J_v$ be its set of split features and put
\[
 a_{vi}=\prod_{e\in[r,v]:i(e)=i}r_e,\qquad
 b_{vi}=\prod_{e\in[r,v]:i(e)=i}b_e .
\]
Both factors default to one off $J_v$. Repeated occurrences of a feature belong to the same factor. Thus
\begin{equation}
 m_v(\mathbf p)=\prod_{i\in J_v}[(1-p_i)a_{vi}+p_i b_{vi}].
 \label{eq:product}
\end{equation}
A leaf contribution to $\partial_{p_i}F(t\one)$ has degree at most $|J_\ell|-1$ in $t$, since differentiating removes one affine factor. With $d=\max_\ell |J_\ell|$, $q=\lceil d/2\rceil$ Gauss--Legendre nodes on $[0,1]$ therefore integrate all the first-order attributions exactly in arithmetic with exact nodes and weights. The multilinear-gradient algorithm, the quadrature reduction, and telescoping over repeated features appear in \citet{li2026treegrad,wettenstein2026quadrature,mohammadi2026quadrashap}, building on the polynomial methods of \citet{yu2022linear}. Our concern below is which of the intermediate quantities must coexist in memory.

\paragraph{A repeated-feature example.}
Take a root split on feature $1$ with equal covers, and send the query left when feature $1$ is revealed. On the left, split on feature $2$ with equal covers, with query-side value $4$ and sibling value $0$. On the right, split again on feature $1$ with equal covers and leaf values $2,-2$. The four mask values in the order $\varnothing,\{1\},\{2\},\{1,2\}$ are $1,2,2,4$. Each right leaf has reaching mass $(1-p_1)/4$, since revealing feature $1$ has already excluded that entire branch. The circuit's root value is $1+p_1+p_2+p_1p_2$, giving $\phi_1=\phi_2=3/2$. Resampling the reveal bit at the second split would change the game.

\subsection{The squared-loss game}
\label{sec:quadraticgames}

For a fixed observation $y$, the cover game first computes a masked
prediction $v_x(S)$ by averaging over unresolved tree routes. Assign
the payoff $\tfrac12(y-v_x(S))^2$ to that subset $S$. Applying
\eqref{eq:owen} to this payoff requires a second average, now over
random reveal subsets. Squaring the averaged prediction
$\E_{\mathbf p}[v_x(S)]$ at this second stage would generally change
the attribution. Taking the mean of squared errors over unresolved
routes within a fixed mask also defines a different payoff.

For an additive ensemble, let $L$ be the total number of leaves and
write $v(S)=\sum_{\ell=1}^L c_\ell f_\ell(S)$, with one term per
leaf and one factor per distinct feature.
The product $f_\ell(S)f_r(S)$ uses the same reveal bit in both factors
at every feature $j$. Hence its hidden factor is
$a_{\ell j}a_{rj}$ and its revealed factor is $b_{\ell j}b_{rj}$,
where absent features have both factors equal to one. The extension
of $v(S)^2$ is consequently
\[
 G(\mathbf p)=\sum_{\ell,r=1}^L c_\ell c_r
 \prod_{j\in J_\ell\cup J_r}
 \bigl[(1-p_j)a_{\ell j}a_{rj}+p_j b_{\ell j}b_{rj}\bigr].
\]

\paragraph{Quadratic expansion.}
For a single tree, put $\rho_\ell=y-c_\ell$ and let
$A_{\ell r,j}=a_{\ell j}a_{rj}$ and
$B_{\ell r,j}=b_{\ell j}b_{rj}$.
For feature $i$, define a symmetric array indexed by leaf pairs:
\begin{equation}
 K_i(\ell,r)=
 (B_{\ell r,i}-A_{\ell r,i})
 \int_0^1
 \prod_{j\in(J_\ell\cup J_r)\setminus\{i\}}
 \bigl[(1-t)A_{\ell r,j}+tB_{\ell r,j}\bigr],dt .
 \label{eq:pair-kernel}
\end{equation}
With an absent feature assigned both factors equal to one, the entry
vanishes if $i$ appears on neither path. The attribution of the
half-squared loss is $\tfrac12\rho^{\mathsf T}K_i\rho$. This
expression is a contraction after the entries have been computed.
Computing an entry involves the union of two paths, including any
repeated features, followed by integration of the resulting
product. Each feature has its own array, and the revealed factors
depend on the query. Materializing the arrays would defeat the
space bound.
The shared mask accounts for the extra work even at one feature.
The difference between its shared-mask factor and the product of
the two separately averaged factors is
\[
 t(1-t)(b_{\ell j}-a_{\ell j})(b_{rj}-a_{rj}).
\]
The separately averaged factors correspond to an independent
reveal mask for each path and define a different game. In
\eqref{eq:pair-kernel} every pair can be processed independently
and added to the same output. This gives a choice between streaming
the pairs through a small workspace and processing many pairs at
once. Section~\ref{sec:allocationcompute} gives both; each computes the
entries as needed and accumulates their contributions directly into
the feature vector.

\paragraph{Scope of the quadratic game.}
For boosting, Q-SHAP \citep{jiang2025qshap} allocates stagewise reductions in squared loss,
using residuals from the preceding full-feature stages
\citep[Section 4]{jiang2025qshap}. Our payoff applies the same feature
mask to the whole ensemble before squaring,
so its pairs can come from different trees. Its bound concerns live
workspace for that payoff.

\paragraph{A check on the squared payoff.}
A two-feature example illustrates the hypothetical shortcut of
squaring after averaging over reveal subsets. Take the payoff $v(S)^2$
for a single leaf term $v$ to isolate the quadratic term. Its hidden and
revealed factors are
$(a_1,b_1)=(1/2,1)$ and $(a_2,b_2)=(0.9,0)$. Write
$F(\mathbf p)=\E_{\mathbf p}[v(S)]$ for the multilinear extension of
$v$. Squaring it gives $H(\mathbf p)=F(\mathbf p)^2$, which averages
a product under two independent reveal masks. The multilinear
extension of $v(S)^2$ instead uses a single mask for both factors.
In this example the functions are
\[
 G(\mathbf p)=\E_{\mathbf p}[v(S)^2]
    =\left(\tfrac14+\tfrac34p_1\right)0.81(1-p_2),
 \qquad H(\mathbf p)=\bigl[(\tfrac12+\tfrac12p_1)0.9(1-p_2)\bigr]^2.
\]
The Shapley vector from $G$ is $(0.303750,-0.506250)$.
Integrating the coordinate derivatives of $H$ gives
$(0.168750,-0.371250)$. Both vectors sum to $-0.202500$.
On the diagonal, the sum of the coordinate derivatives is the
derivative along the diagonal, and $H$ agrees with $G$ at both
endpoints. Thus the efficiency check passes exactly even though
each coordinate differs by $0.135$. 

\subsection{A fixed quadrature budget can reverse an attribution}
\label{sec:fixedquadrature}

Take $d$ consecutive splits on distinct binary features. Every
left branch ends at a zero leaf and the final right branch ends
at a unit leaf. Set each right cover fraction to $r$ and explain
the all-ones query. The coalition worth is $v(S)=r^{d-|S|}$.
By symmetry and efficiency, each attribution is $(1-r^d)/d$.
The integrand for each coordinate is
$(1-r)(r+(1-r)t)^{d-1}$. With $r=1/2$ and $d=96$, it has degree
$95$ and contributes most near $t=1$.

The CPU implementation in XGBoost~3.4.1 uses eight fixed
Gauss--Legendre nodes after the substitution $t=s^2$
\citep{xgboost341quadrature}. The transformed integrand has degree
$2d-1$ in $s$, so the ordinary degree guarantee for this
eight-node rule covers $d\leq 8$. The chain then has an attribution
sum of $0.722909$ in XGBoost and $0.722910$ when we evaluate the
same rule in Rust with double precision. The exact sum is
$1-2^{-96}$. Add an equal-cover stump whose value is
$-0.018$ when feature~1 is one and zero otherwise. Its
contribution to the first feature is $-0.009$, so the
exact first-feature attribution is $+0.001416667$ to nine
decimal places. XGBoost~3.4.1 reports $-0.001469697$.
The close agreement of the two fixed-rule sums identifies
quadrature error in this example. The same fixed rule was faster
than the earlier implementation in our comparisons.
\citet{wettenstein2026quadrature} report a maximum absolute
difference of $1.86\times10^{-11}$ against TreeGrad-Shap on nine
supported benchmarks. We have no estimate of how often the chains
in this example occur in trained models. An LLM assisted in finding
the counterexample.

\begin{center}
\small
\begin{tabular}{@{}lrr@{}}
\toprule
Evaluation & Chain attribution sum & Feature 1 after the stump \\
\midrule
Closed form & $1.000000000$ & $+0.001416667$ \\
XGBoost 3.2.0, original recurrence & $1.000000030$ & $+0.001416667$ \\
XGBoost 3.4.1, fixed quadrature & $0.722909063$ & $-0.001469697$ \\
CatBoost 1.2.10, \texttt{Regular} & $1.000000000$ & $+0.001416667$ \\
\bottomrule
\end{tabular}
\end{center}

The efficiency residual $f(x)-v(\varnothing)-\sum_i\widehat\phi_i$
detects the missing mass in the chain. Coordinate errors can cancel
in this residual. For instance, take two copies of the chain on
disjoint feature sets and reverse all the leaf values in the second
copy. The two fixed-rule errors cancel in the sum and persist on the
individual features.

For the dispatch example, include the stump in each copy and
negate its leaves along with those of the second chain. Both
Shapley allocation and fixed quadrature are linear in leaf values.
Thus for each corresponding pair the exact contributions are
$(a,-a)$ and the computed contributions are $(b,-b)$.
For the two designated readings, $a>0>b$. Indeed the independent
 double-precision sum gives $b \simeq 0.722910/96-0.009<0$. The
 introduction shows the measured CPU value and its negative.
Every pair sums to zero under either rule. An independent
equal-cover alarm stump with leaves $0$ and $2$, queried on the
second leaf, adds exactly one to the score increment and to the
attribution sum under either rule in exact arithmetic. The dispatch
decision reverses even with a nonzero increment and zero residual.

\paragraph{Other backends and a finite-precision failure.}
CatBoost's \texttt{Regular} path reproduced the closed form on both
the chain and the chain plus stump. Its recursive path copies can
occupy $\Theta(D^2)$ words on deep trees with distinct splits
\citep{catboost1210shapsource}. Its separate \texttt{Exact} API
setting rejects these asymmetric trees. On a second chain of depth
32 with $r=0.01$, CatBoost's \texttt{Regular} path and the older
XGBoost recurrence gave finite values agreeing with the closed
form. XGBoost~3.4.1 returned nonfinite first-order contributions in
that test. All supplied covers were positive. Double-precision
evaluation of the fixed rule gave finite values on the same game,
so this second test concerns finite-precision evaluation.

\subsection{Underflow in fixed-precision kernels}
\label{sec:underflow}

Quadrature kernels multiply factors $(1-t)a+tb$ along a path before
they multiply by a leaf value. On a deep path with small covers these
products can leave the double-precision range long before the
attribution does. Take one chain on $F$ distinct features whose
coalition worth is $Vc^F$ for the empty coalition and zero otherwise.
Every exact attribution is then $-Vc^F/F$, and the attributions sum to
$-Vc^F$. With $F=128$, $c=0.002642$ and $V=3\times10^{38}$, the
product $c^F\approx10^{-330}$ lies below the smallest subnormal double,
while $Vc^F\approx3\times10^{-292}$ and each attribution, about
$-2.4\times10^{-294}$, are normal numbers. A kernel that forms the path
product first returns zero for every feature. IEEE arithmetic does not
report this: the product rounds to a subnormal or to zero, and the
computation continues. The C++ kernel of shapiq~1.9.0 has no check for this. We instrumented
its row products to count values that fall below the normal range
without changing its output.

On the chain above, the degree-matched rule has 64 nodes, and at each
node the path product fell below the subnormal range. Shapiq's counter
recorded 64 underflows, and shapiq returned exactly zero for all 128
features. The exact attributions are $-2.384\times10^{-294}$, so its
relative error is one on every coordinate. Its efficiency residual is
$3.05\times10^{-292}$, which passes any absolute tolerance, so the
usual efficiency check does not catch the failure. The Rust
transcription of shapiq's algorithm returned the same zeros.
Section~\ref{sec:certificate} returns to this chain.

\subsection{Roots of unity and cancellation}
\label{sec:rootsprelim}

Jiang et al. use the same leaf-pair principle for quadratic loss and
bound the arithmetic work by $O(L_t^2D^2)$ for one tree with $L_t$
leaves and one observation \citep[Section 3 and Appendix D]{jiang2025qshap}.
To see the link between the two numerical representations, fix a
pair with $s$ distinct features and write its shared-mask endpoint
factors as $(A_j,B_j)$. For feature $i$, let $c_k$ be the coefficient
of $z^k$ in $\prod_{j\ne i}(A_j+B_jz)$. Then
\begin{equation}
 \int_0^1 \prod_{j\ne i}[(1-t)A_j+tB_j]\,dt
   =\sum_{k=0}^{s-1} c_k\frac{k!(s-1-k)!}{s!}.
 \label{eq:roots-to-gl}
\end{equation}
The attribution is this quantity times $B_i-A_i$ and the pair's
payoff coefficient. The integral can instead be taken directly at real Gauss--Legendre nodes. The
nonnegative routing factors are evaluated on $[0,1]$, and the
truncation error is zero in exact arithmetic when $2q\ge s$.
Equation~\eqref{eq:roots-to-gl} also holds for a single leaf path,
which is the first-order case in Section~\ref{sec:scalar}. In that
case the degree depends on distinct features on one path. In the
quadratic game it depends on the union of two paths. The use of
real quadrature for first order attribution follows earlier work
\citep{li2026treegrad,wettenstein2026quadrature,mohammadi2026quadrashap}.

Q-SHAP instead evaluates the contraction \eqref{eq:roots-to-gl} by
evaluating the product at the $s$-th roots of unity and applying an
inverse discrete Fourier transform \citep{jiang2025qshap}. Here $s$ is the number of distinct features of
a leaf, or of a leaf pair for squared loss. This is the minimum number
of points the formula needs, exact in exact arithmetic, and there is no
order to choose. On the unit circle, however, the product reaches
$\prod_j(A_j+B_j)$, up to $2^{s}$, while the result is a contraction
with Beta weights that fall to about $2^{-s}$ in the middle. The
transform is well conditioned. Every recovered coefficient therefore
carries an absolute error of roughly $u\prod_j(A_j+B_j)$, and the
relative error of the answer grows exponentially with $s$. Real
quadrature on $[0,1]$ keeps every factor in $[0,1]$ and every weight
positive, so it has no such cancellation. In our measurements the
roots-of-unity answers were accurate for pairs of up to about 20
features. At 64 features, about half of them fell outside the intervals of
Section~\ref{sec:forestloss}, and at 128 the largest error was $25.7$ on
attributions of order one (Table~\ref{tab:forest-loss}).

\FloatBarrier
\section{Exact computation in small space}
\label{sec:allocationcompute}
Let $L=|\mathcal L|$ and let $D$ be the maximum root-to-leaf depth. The original TreeSHAP algorithm uses a path array of length $O(D)$ with a copy at each active recursion depth, yielding $O(M+D^2)$ memory and $O(LD^2)$ arithmetic \citep{lundberg2018tree}. The square comes from live copies of cardinality state. The attributions themselves can be added to the output as soon as a leaf contribution is known.
Space below counts live arithmetic words, including the $M$ output
entries, with the stored model treated as read-only input. Arithmetic
operation counts and working-word counts are separate from bit
complexity and floating-point error.

\subsection{Midpoint recomputation of leaf contributions}
\label{sec:midpoint}

Fix a leaf $\ell$ and write $s=|J_\ell|$. Define
\[
 P_\ell(z)=\prod_{j\in J_\ell}(a_{\ell j}+b_{\ell j}z).
\]
For $i\in J_\ell$, the leaf contribution to feature $i$ is
\begin{equation}
 y_\ell(b_{\ell i}-a_{\ell i})
 \sum_{k=0}^{s-1}\frac{k!(s-1-k)!}{s!}
 [z^k]\prod_{j\in J_\ell\setminus\{i\}}(a_{\ell j}+b_{\ell j}z).
 \label{eq:coefficients}
\end{equation}
In a uniform reveal order only the relative order of the $s$ path features affects this leaf. The coefficient counts the weights of all size-$k$ predecessor sets within those features. This proves \eqref{eq:coefficients}, including the elimination of dummy features off the path.

Suppress the leaf subscript and write $f_i(z)=a_i+b_i z$.
For a block $I$ of $k$ distinct features and a vector
$\lambda=(\lambda_0,\ldots,\lambda_{k-1})$, define
\begin{equation}
 R_i(I,\lambda)=\sum_{j=0}^{k-1}\lambda_j
                  [z^j]\prod_{h\in I\setminus\{i\}}f_h(z),
 \qquad i\in I.
 \label{eq:recoveryfunctional}
\end{equation}
At the initial call, $I=J_\ell$ and
$\lambda_j=j!(s-1-j)!/s!$. The leaf contributes
$y_\ell(b_i-a_i)R_i(I,\lambda)$ to output $i$.
The internal calls inherit modified weights that retain the factors
outside their block.

For $k\geq2$, split $I$ at its midpoint into $A,B$, of sizes
$a=\lfloor k/2\rfloor$ and $b=\lceil k/2\rceil$. Rebuild
\[
 P_A(z)=\prod_{i\in A}f_i(z)=\sum_{j=0}^{a}p^A_jz^j,
 \qquad
 P_B(z)=\prod_{i\in B}f_i(z)=\sum_{j=0}^{b}p^B_jz^j.
\]
The summaries sent to the two halves are
\begin{equation}
 \begin{aligned}
  \lambda^A_u&=\sum_{j=0}^{b}p^B_j\lambda_{u+j},
       &&0\leq u<a,\\
  \lambda^B_u&=\sum_{j=0}^{a}p^A_j\lambda_{u+j},
       &&0\leq u<b.
 \end{aligned}
 \label{eq:midpointweights}
\end{equation}
Thus each sibling polynomial is absorbed into the weight vector of
the other half.

\paragraph{The dynamic program and recovery.}
For an ordered block $I=(i_1,\ldots,i_k)$, the coefficient dynamic
program has states
\[
 p^{(0)}_0=1,\qquad
 p^{(j)}_u=a_{i_j}p^{(j-1)}_u+b_{i_j}p^{(j-1)}_{u-1},
 \qquad 0\leq u\leq j,
\]
with out-of-range entries zero. Its last row is the coefficient
vector of $\prod_{i\in I}f_i(z)$. Descending updates retain one
row. Algorithm~\ref{alg:midpointrecovery} uses those rows to recover
every requested feature contribution.

\begin{figure}[tbp]
\small
\hrule
\smallskip
\begin{algorithm}[Midpoint recovery of a leaf's explanation]
\label{alg:midpointrecovery}
\textbf{Input:} fixed leaf factors $(a_i,b_i)_{i\in J}$, leaf value
$y$, a nonempty block $I\subseteq J$, its weight vector $\lambda$, and a
shared output $\Phi\in\mathbb R^M$.\\
\textbf{Output:} add $y(b_i-a_i)R_i(I,\lambda)$ to $\Phi_i$ for
each $i\in I$; the call consumes $\lambda$.
\begin{tabbing}
\hspace{1em}\=\hspace{1.5em}\=\kill
\textbf{procedure} $\textsc{Coefficients}(I)$\\
\>$P\gets(1)$; $k\gets0$\\
\>\textbf{for each} $i\in I$ \textbf{do}\\
\>\>$k\gets k+1$; append a zero entry to $P$\\
\>\>\textbf{for} $j=k,k-1,\ldots,1$ \textbf{do}
  $P_j\gets a_iP_j+b_iP_{j-1}$\\
\>\>$P_0\gets a_iP_0$\\
\>\textbf{end for}; \textbf{return} $P$\\[0.5ex]
\textbf{procedure} $\textsc{Recover}(I,\lambda,y)$\\
\>\textbf{if} $I=\{i\}$ \textbf{then}\\
\>\>$\Phi_i\gets\Phi_i+y(b_i-a_i)\lambda_0$\\
\>\>release $\lambda$; \textbf{return}\\
\>\textbf{end if}\\
\>Bisect $I$ into consecutive blocks $A,B$\\
\>$p^A\gets\textsc{Coefficients}(A)$;
  $p^B\gets\textsc{Coefficients}(B)$\\
\>Form $\lambda^A,\lambda^B$ by \eqref{eq:midpointweights}\\
\>Release $p^A,p^B,\lambda$\\
\>$\textsc{Recover}(A,\lambda^A,y)$\\
\>$\textsc{Recover}(B,\lambda^B,y)$\\
\textbf{end procedure}
\end{tabbing}
\end{algorithm}
\smallskip
\hrule
\end{figure}

Algorithm~\ref{alg:treeexplanation} supplies the leaf factors and
initial weights to this recovery. It returns the explanation vector
and its baseline. The same feature's repeated splits update one
factor, while scalar saves restore that factor when a branch ends.
The coefficient rows are rebuilt at a recovery call and released
there; no table of all intermediate solutions is retained.

\begin{theorem}[Midpoint recomputation and its working space]
\label{thm:midpoint}
For nonnegative prescribed cover fractions,
Algorithm~\ref{alg:treeexplanation}, using
Algorithm~\ref{alg:midpointrecovery}, computes the path-dependent
Shapley values in
\begin{equation}
 O\!\left(M+L+\sum_{\ell\in\mathcal L}|J_\ell|^2\right)
       \subseteq O\bigl(M+L(1+d^2)\bigr)
 \label{eq:midpointtime}
\end{equation}
arithmetic operations and $O(M+D)$ query words, including the output.
\end{theorem}
\begin{proof}
\emph{Recovery.}
For $i\in A$, expand the product over $B$ in
\eqref{eq:recoveryfunctional} and collect the degree contributed by
$A\setminus\{i\}$. This gives
\[
 R_i(I,\lambda)=R_i(A,\lambda^A).
\]
The identity for $i\in B$ is symmetric. For a singleton $I=\{i\}$,
$R_i(I,\lambda)=\lambda_0$, so its contribution is added directly to
output $i$. Induction proves all the leaf contributions in
\eqref{eq:coefficients}, including when a factor has a zero coefficient.
Repeated occurrences of a split feature have already been combined
in its one factor; the midpoint split is over distinct features.

\emph{Schedule.}
Blocks are spans of the leaf's active-feature list. A call rebuilds
its two sibling polynomials, forms the two transferred weight vectors,
releases its own, and recovers the halves in turn, so only the second
half's vector waits while the first is processed.

Multiplying $k$ linear factors successively takes $O(k^2)$ work and
$O(k)$ words. The two contractions in \eqref{eq:midpointweights}
cost $O(ab+k)$ work. Consequently the time $T(k)$ and live space
$S(k)$ for recovery from a length-$k$ weight vector satisfy
\begin{equation}
 \begin{aligned}
 T(k)&\leq T(\lfloor k/2\rfloor)+T(\lceil k/2\rceil)+O(k^2)
       =O(k^2),\\
 S(k)&\leq S(\lceil k/2\rceil)+O(k)=O(k).
 \end{aligned}
 \label{eq:midpointrecurrences}
\end{equation}
The quadratic work over one level contracts geometrically, with
total $O(s^2/2^j)$ at level $j$ up to rounding. The pending vectors
and scratch buffers along an active recursion branch have total
length $O(s+s/2+s/4+\cdots)=O(s)$. This accounts for the
recomputation without an additional logarithmic time factor.

\emph{Tree traversal.}
A depth-first traversal keeps the active feature factors and list,
and saves only the scalar values changed at each edge. Restoring
those saved values handles repeated features and zero covers.
A leaf with $s=0$ contributes only to the baseline. Otherwise
initialize its $s$ weights in $O(s)$ work using
$\lambda_0=1/s$ and
$\lambda_{j+1}=\lambda_j(j+1)/(s-1-j)$, then run the recovery.
The leaf buffers are reused at the next leaf. There are $O(L)$
vertices in a binary tree, so the traversal and output initialization
give \eqref{eq:midpointtime}. The path stack uses $O(D)$ words,
the feature arrays and output use $O(M)$, and the leaf recovery
uses $O(s)\subseteq O(M)$.
\end{proof}

\begin{figure}[tbp]
\small
\hrule
\smallskip
\begin{algorithm}[Recovering the complete tree explanation]
\label{alg:treeexplanation}
\textbf{Input:} a fixed binary decision tree, query $x$, prescribed
cover fractions $r_e$, branch indicators $b_e$, and leaf values $y_\ell$.\\
\textbf{Output:} all Shapley values $\Phi$ and baseline $v_0$, with
$v_x([M])=v_0+\sum_i\Phi_i$.
\begin{tabbing}
\hspace{1em}\=\hspace{1.5em}\=\kill
$\Phi\gets0\in\mathbb R^M$; $v_0\gets0$; $J\gets$ empty list\\
For every feature $i$, set $a_i\gets1$, $b_i\gets1$, $n_i\gets0$\\[0.5ex]
\textbf{procedure} $\textsc{Visit}(v)$\\
\>\textbf{if} $v$ is a leaf \textbf{then}\\
\>\>$v_0\gets v_0+y_v\prod_{i\in J}a_i$; $s\gets|J|$\\
\>\>\textbf{if} $s>0$ \textbf{then}\\
\>\>\quad Allocate $\lambda\in\mathbb R^s$; set $\lambda_0\gets1/s$\\
\>\>\quad \textbf{for} $j=0,\ldots,s-2$ \textbf{do}
  $\lambda_{j+1}\gets\lambda_j(j+1)/(s-1-j)$\\
\>\>\quad $\textsc{Recover}(J,\lambda,y_v)$\\
\>\>\textbf{end if}; \textbf{return}\\
\>\textbf{end if}\\
\>$i\gets$ the split feature at $v$\\
\>\textbf{for each child} $w$ of $v$ \textbf{do}\\
\>\>Save $(a_i,b_i,n_i,|J|)$ on the traversal stack\\
\>\>\textbf{if} $n_i=0$ \textbf{then} append $i$ to $J$\\
\>\>$a_i\gets a_ir_{(v,w)}$; $b_i\gets b_ib_{(v,w)}$;
  $n_i\gets n_i+1$\\
\>\>$\textsc{Visit}(w)$\\
\>\>Restore $(a_i,b_i,n_i)$ and the saved length of $J$\\
\>\textbf{end for}\\
\textbf{end procedure}\\[0.5ex]
$\textsc{Visit}(r)$; \textbf{return} $(\Phi,v_0)$
\end{tabbing}
\end{algorithm}
\smallskip
\hrule
\end{figure}

The quadratic term in \eqref{eq:midpointrecurrences} pays for
recomputation. The crucial property is that a child needs only as
many weights as it has factors; retaining a full root-sized message
at every level would give a different space recurrence. The proof
therefore uses the product structure of TreeSHAP, in addition to
the recomputation principle of \citet{guha2008spacetime}.
Leafwise additivity is also used by \citet{mitchell2022gputreeshap}.
With nonnegative covers, all coefficient products and transferred
weight vectors are nonnegative. Signed leaf multipliers enter when
the recovered values are added to the output.

\subsection{Midpoint recovery for leaf pairs}
\label{sec:midpointpairs}

For fixed coefficients $q_0,q_1,q_2$, the Shapley vector of
$q_0+q_1v(S)+q_2v(S)^2$ can be recovered in
\begin{equation}
 O\!\left(M+L^2+
           \sum_{\ell,r=1}^L|J_\ell\cup J_r|^2\right)
       \subseteq O\bigl(M+L^2(1+D^2)\bigr)
 \label{eq:quadraticrecoverywork}
\end{equation}
arithmetic operations and $O(M+D)$ live words, with output included
and model storage excluded. Two depth-first traversals enumerate the
pairs, restarting the inner traversal at each outer leaf. Save and
restore the changed feature factors on each path to support repeated
splits and zero covers. Each pair uses the midpoint recovery of
Section~\ref{sec:midpoint} on its feature union, accumulates into the
shared output, and releases its temporary state. The linear term
uses the original leaf schedule, and the constant has zero
allocation. The quadratic dependence on the size of a pair's feature
union concerns arithmetic work. The memory bound follows from reusing
the two path states and the midpoint workspace across the $L^2$ pairs.
The precision estimates in Section~\ref{sec:precision} apply to the
expanded, weighted pair terms.

\FloatBarrier
\subsection{Quadrature folds}
\label{sec:scalar}

\paragraph{One quadrature node at a time.}

Fix $t\in(0,1)$ and abbreviate $P_v=m_v(t\one)$. The active factor and its logarithmic derivative in feature $i$ are
\[
 B_{vi}=(1-t)a_{vi}+t b_{vi},\qquad
 g_{vi}=\frac{b_{vi}-a_{vi}}{B_{vi}}.
\]
They default to $1$ and $0$, respectively, off the path. On entering $e=(u,v)$ only feature $i(e)$ changes. Its product state gives $P_v=P_u B_{vi(e)}/B_{ui(e)}$. Write $\delta_e=g_{vi(e)}-g_{ui(e)}$. The increments in $g$ telescope on each leaf path, so
\begin{equation}
 \partial_{p_i}F(t\one)=\sum_{e=(u,v):i(e)=i}\delta_e Q_v,
 \qquad Q_v=\sum_{\ell\text{ below }v}y_\ell P_\ell.
 \label{eq:telescoping}
\end{equation}
A scalar DFS pushes the changed feature state and the current prefix product, accumulates $Q_v$ on return from the children, and adds the corresponding term to the output. This is the single-node version of the telescoping fold used by the quadrature algorithms \citep{wettenstein2026quadrature,mohammadi2026quadrashap}. Running the nodes in sequence, with their weights applied directly to the common output, takes $O(M+qL)$ arithmetic work and $O(M+D)$ query words. With $b$ quadrature nodes in flight, the corresponding bound is $O(M+bD)$ for $1\leq b\leq q$. The choice trades simultaneous evaluation for live workspace.

\paragraph{Ensembles.}
For an additive forest prediction, multiply the tree contributions by their model weights and accumulate into one output vector. With tree-specific counts $L_j,d_j$, folding each tree at its own order takes $O(M+\sum_j L_j\lceil d_j/2\rceil)$ arithmetic work for nontrivial trees and reuses the same query workspace. Constant trees contribute only to the baseline.

\subsection{Pair folds and forests}
\label{sec:pairfolds}

For a normalized cover tree, conditional on a single feature mask
$S$, take two independent leaf draws with masses $m_\ell(S)$ and
$m_r(S)$. The expectation of $\tfrac12\rho_\ell\rho_r$ under these
draws is $\tfrac12(y-v_x(S))^2$. Grafting a second copy of the tree
at each original leaf realizes this as an ordinary cover-tree game.
Both copies use the same reveal bit for a feature. A binary tree
with $L$ leaves then has $2L^2-1$ stored nodes and depth at most $2D$.
The expanded tree provides a reference representation.

The measured implementation keeps the original tree, a residual
and a traversal rank at each leaf, and the largest leaf rank below
each split. At an outer leaf, it traverses the original tree again
with the outer path's feature state still active. Symmetry allows
it to retain only inner leaves whose ranks are at least the outer
rank. It uses the residual product on an off-diagonal pair and half
the square on the diagonal. A maximum rank below the outer rank
allows an entire inner subtree to be skipped. The two traversals
share their path factors while evaluating the product, and undo
their updates on return. Model storage is linear in $L$, with
$O(M+D)$ live traversal words for a serial query at fixed SIMD width.
The adapter checks exact cover normalization and exact
representability of its residuals. The quadrature order uses the
maximum number of distinct features in a nonzero pair.

The implicit traversal changes the arithmetic as well as the
representation. For one node $t$, carry the shared-mask prefix mass
through both traversals. A split changes just one feature factor.
On return from a child, its signed payoff-weighted subtree mass
$Q_v$ supplies the edge contribution $\delta_e Q_v$ in
\eqref{eq:telescoping}. Each original outer edge is visited a
constant number of times. Each inner edge is visited a constant
number of times for a given outer leaf. The returned inner root
mass becomes the payoff-weighted subtree mass at that outer leaf.
This saves the feature-union scan for each terminal pair. With all
quadrature weights accumulated into a common output, the resulting
serial schedule takes $O(M+qL^2)$ arithmetic work and $O(M+D)$ query
words at fixed SIMD width. First order uses the same edge recurrence
with no second traversal and costs $O(M+qL)$ work. In contrast, a
pair-local method does a fresh coefficient recovery or prefix--suffix
sweep on each union. Their
work per pair is $O(s^2)$ for midpoint and $O(qs)$ for quadrature.
The worst-case $L^2$ term counts the pairs visited by this schedule.
It gives no lower bound on the work required to explain squared loss.

\paragraph{Forests.}

For a forest, the payoff $\tfrac12 v(S)^2$ of
Section~\ref{sec:quadraticgames} pairs leaves from different trees
under one mask. The pair traversal extends directly. At an outer leaf
the inner traversal restarts at the root of the same tree and of every
later tree, with the outer path's feature state still active, and
ranks are global across the forest. The pairs of two trees $A\le B$
need the Gauss order $\lceil s_{AB}/2\rceil$, where $s_{AB}$ is the
largest feature union of a nonzero leaf pair drawn from the two trees.
We group tree pairs by this order and fold each group at its own rule.
The pair kernel then costs about $\sum_{A\le B}L_A|T_B|q_{AB}$ node
evaluations per query, where $|T_B|$ counts the nodes of tree $B$. Its
live state is a few megabytes per worker. A balanced
depth-ten tree contributes 1024 leaves and few features per path, so
a forest of such trees is limited by its $L^2$ leaf pairs, not by its
quadrature order.

\subsection{A table over feature subsets}
\label{sec:subsettable}

At a node $t$ write $\tau=t(1-t)$,
$f_{\ell j}=(1-t)a_{\ell j}+tb_{\ell j}$ and $d_{\ell j}=b_{\ell j}-a_{\ell j}$.
Writing each reveal indicator as $t$ plus a centered variable of
variance $\tau$ expands the masked prediction in products of those
variables, and orthogonality gives
\begin{equation}
 G(t\one)=\sum_{U}\tau^{|U|}W_U^2,\qquad
 W_U=\sum_{\ell:\,U\subseteq J_\ell}c_\ell
     \prod_{j\in U}d_{\ell j}\prod_{j\in J_\ell\setminus U}f_{\ell j},
 \label{eq:subsettable}
\end{equation}
where $U$ ranges over subsets of single leaf paths. Differentiating
along the diagonal gives
\[
 \phi_i=\tfrac12\int_0^1\sum_{U\ni i}\tau^{|U|-1}W_U
   \bigl[(1-2t)W_U+2W_{U\setminus\{i\}}\bigr]\,dt .
\]
The integrand has the degree of the pair game, so the same Gauss order
is exact. The subsets that occur depend only on the model and receive
table indices once. Per query and node, the leaves scatter
$\sum_\ell 2^{|J_\ell|}$ subset values into the table, and a second
pass reads the attributions from it. The $L^2$ pairs are replaced by
subsets of distinct path features, and leaves that share a subset
share an entry. A ten-tree balanced forest at 128 features has
8.9 million leaf subsets and 2.6 million table entries.

\FloatBarrier
\section{Certifying one computation}
\label{sec:certification}
\label{sec:decision-stream}

\label{sec:streamstrap}
Section~\ref{sec:fixedquadrature} separates two failures. Beyond the
degree it integrates exactly, the fixed eight-node rule computes a
different functional of the tree; no working precision repairs that,
and a rounding certificate for the fixed rule would certify the wrong
number. The second test in that section is a finite-precision failure
of a computation whose functional is adequate. We therefore fix the
functional first, with degree-matched quadrature at
$q=\lceil d/2\rceil$ nodes and midpoint recomputation as the exact
reference, and then bound the arithmetic error in two ways. An a priori
budget (Section~\ref{sec:precision}) states how many working bits
suffice for every tree of a given size. For the stacked midpoint
schedule on a balanced tree of depth 10 with 1024 leaves, it asks for
$p_{\rm out}+13$ significand bits, which guarantees eleven output bits
in single precision and none in half precision. An a posteriori
certificate (Section~\ref{sec:certificate}) is computed alongside each
answer from the masses that actually occurred, and a driver
(Section~\ref{sec:ladder}) uses it to decide, query by query, whether a
cheap answer can stand. A smaller rule or a pruned tree is charged to
the same decision test (Section~\ref{sec:cpu-streamstrap}).

\subsection{A priori: working precision from the size of the tree}
\label{sec:precision}

The budget of this subsection is computed from the model alone. It is
meant for choosing formats before deployment, including the 4- and
8-bit formats discussed in Section~\ref{sec:ladder}. The forest
measurements of Sections~\ref{sec:firstorder} and~\ref{sec:loss} do
not use it.

The midpoint recurrence accepts arbitrary prescribed nonnegative
cover and cardinality weights. Its recovery identities do not depend
on whether those inputs were stored in floating point, as rational
numbers, or on a geometric grid. With the Shapley cardinality weights
kept exact, it computes exact cover-game Shapley values for a fixed
quantized tree under exact arithmetic. The working-word bound controls
how many states are live;
it does not set their bit width or the error in a quantized model.

\paragraph{Rounding positive covers.}
Let $g=1+\epsilon>1$. At a binary split, round each positive cover
fraction $r_e$ down to a raw grid value $\bar r_e=g^{-k_e}$ satisfying
$r_e/g\leq\bar r_e\leq r_e$, retain structural zeros, and normalize
the two raw values to sum to one. Then the normalized fractions obey
\[
 g^{-1}r_e\leq\widetilde r_e\leq gr_e.
\]
The raw exponents can be stored; normalized fractions are evaluated
from the pair. Quantization in the following proposition keeps split
features, thresholds, and query routes fixed.

\begin{proposition}[Cover quantization and attribution error]
\label{prop:coverquantization}
Consider two cover games on the same depth-$D$ tree, with the same
zero covers, normalized outgoing fractions, and
$g^{-1}r_e\leq\widetilde r_e\leq gr_e$ on positive covers.
Let $B_y=\max_\ell y_\ell-\min_\ell y_\ell$ and suppose
$|\widetilde y_\ell-y_\ell|\leq\delta_y$. Put
$t_D=\tanh(D\log(g)/2)$. Uniformly over queries, masks, and features,
\begin{equation}
 \begin{aligned}
 |\widetilde v_x(S)-v_x(S)|&\leq B_yt_D+\delta_y,\\
 |\widetilde\phi_i(x)-\phi_i(x)|&\leq2(B_yt_D+\delta_y).
 \end{aligned}
 \label{eq:quantizationerror}
\end{equation}
\end{proposition}
\begin{proof}
At a fixed mask, a positive leaf probability is a product of at most
$D$ unretained-edge cover fractions; revealed edges have identical
branch indicators. The two leaf laws have the same support and their
likelihood ratios lie in $[g^{-D},g^D]$. Normalized probability laws
whose ratios lie in $[R^{-1},R]$ have total variation at most
$(R-1)/(R+1)$: for $A$ on which the second law exceeds the first,
writing $t=P(A)$ bounds $Q(A)-P(A)$ by both
$(R-1)t$ and $(1-R^{-1})(1-t)$, whose common maximum is that ratio.
Use $R=g^D$. A bounded leaf function changes in expectation by at
most its oscillation times total variation, and changing the leaf
values adds at most $\delta_y$. Each Shapley marginal is a difference
of two coalition values; its weights sum to one. This proves the
second bound.
\end{proof}
In particular $t_D\leq D\log(1+\epsilon)/2\leq D\epsilon/2$.
This gives an additive error budget for geometric cover rounding.
Changing thresholds can change a query's route discontinuously and
is outside the proposition. Rounding a positive cover to zero also
needs a separate omitted-mass budget.

\paragraph{Positive arithmetic and signed output.}
The coefficient polynomials and transferred weight vectors in the
midpoint algorithm are nonnegative. Suppose every addition and
multiplication in a positive arithmetic computation incurs a
multiplicative error in $[e^{-\eta},e^\eta]$, with zeros represented
exactly. For exact input values assign a budget $h=0$; for computed
states use
\begin{equation}
 h(a+b)=\max\{h(a),h(b)\}+1,\qquad
 h(ab)=h(a)+h(b)+1.
 \label{eq:positiveprecision}
\end{equation}
Induction gives $e^{-\eta h(z)}z\leq\widetilde z\leq e^{\eta h(z)}z$.
Thus geometric rounding can be analyzed without assuming that every
intermediate sum remains an exact power of $1+\epsilon$.
If each signed leaf contribution $c_{\ell i}$ is approximated with
its sign retained and relative magnitude error at most $e^{\eta H}-1$,
then, before any additional output-accumulation error,
\[
 |\widetilde\phi_i-\phi_i|
    \leq(e^{\eta H}-1)\sum_\ell|c_{\ell i}|.
\]
Cancellation can make $|\phi_i|$ much smaller than this sum, so a
uniform relative error for the final signed attribution does not
follow. Rounding the cardinality weights also approximates the
allocation functional; they are distinct from the tree's cover weights.

\paragraph{From input precision to output precision.}
The useful objective is a mixed-precision computation: read a low-bit
model, use a wider working state whose precision is chosen from the
tree size and target error, and emit a possibly coarser answer.
This combines discretization with the recomputation schedule, as the
synopsis construction does \citep[Section 3.2]{guha2005shortcut}.
There is no requirement to retain all intermediates exactly merely
because the answer has fewer bits.

\begin{theorem}[A size-dependent working-precision budget]
\label{prop:guardbits}
Let the fixed coded tree have depth $D\geq1$, $L$ leaves, normalized
covers, and leaf-value oscillation $B_y>0$. There is an implementation
of the stacked midpoint schedule with $O(M+D)$ live states and the
same arithmetic-operation bound as Theorem~\ref{thm:midpoint} for which
the following holds. Assume the coded inputs are represented exactly,
each arithmetic operation has relative error at most
$u=2^{-p_{\rm work}}\leq1/2$, and exponent range prevents overflow
and underflow. With
\[
 G=L+D^2+6D+1,\qquad \eta=-\log(1-u),
\]
the numerical attribution satisfies
\begin{equation}
 |\widehat\phi_i-\phi_i|\leq B_y(e^{\eta G}-1).
 \label{eq:guarderror}
\end{equation}
Consequently, to make arithmetic error at most
$B_y2^{-p_{\rm out}}$, it suffices to take
\begin{equation}
 p_{\rm work}\geq
 \max\left\{p_{\rm decode},\,
 p_{\rm out}+\lceil\log_2G\rceil+2\right\},
 \label{eq:guardbits}
\end{equation}
where $p_{\rm decode}$ is enough to represent the coded cover
significands and the centered leaf values exactly. These are significant
precision bits; exponent and sign
storage are accounted for separately.
\end{theorem}
\begin{proof}
Center the leaf values at the midpoint of their range; this does not
change Shapley values. For a leaf $\ell$, let $A_{\ell i}$ be its
Shapley coefficient before multiplication by its centered value.
For a fixed feature, each leaf's coalition marginal has the sign of
$b_{\ell i}-a_{\ell i}$, independent of its predecessor set.
The leaf probabilities before and after revealing the feature are
probability laws, so
\[
 \sum_\ell|A_{\ell i}|\leq2,\qquad
 \sum_\ell|c_{\ell i}|\leq B_y.
\]

Evaluate positive magnitudes and accumulate their positive and
negative totals separately. Maintain a feature's cover product $a$
and its complement $q=1-a$ by the positive updates
\[
 q_{\rm new}=q+r_{\rm sibling}a,\qquad
 a_{\rm new}=r_ea,
\]
using the old product in both updates. The magnitude of
$b_{\ell i}-a_{\ell i}$ is $a_{\ell i}$ if $b_{\ell i}=0$ and
$q_{\ell i}$ if $b_{\ell i}=1$; it needs no nearly canceling
subtraction. The stack restores saved feature states on ascent.
Their multiplicative-error budgets in \eqref{eq:positiveprecision}
are at most $D$ for products and $D+1$ for complements.

For $s\leq D$ active features, forming the root cardinality weights
has budget at most $2s-1$. A coefficient polynomial on $k$ factors
has budget at most $k(D+2)$. Contracting a sibling block of size $b$
therefore increases a transmitted weight's budget by at most
$b(D+3)+1$. Along one recovery branch, sibling sizes sum to $s-1$
and there are at most $\lceil\log_2s\rceil$ contractions. Including
the two final magnitude multiplications gives a leaf budget at most
$sD+5s+\lceil\log_2s\rceil\leq D^2+6D$.
Use the first summand to initialize each contracted sum.
Separate output totals add at most $L$ further rounding steps;
the final subtraction is covered by one additional step in $G$.
Combining the positive relative-error bounds with
$\sum_\ell|c_{\ell i}|\leq B_y$ proves \eqref{eq:guarderror}.

Since $\eta\leq2u$, \eqref{eq:guardbits} gives
$\eta G\leq2^{-p_{\rm out}-1}$. Using $e^t-1\leq2t$ for
$0\leq t\leq1/2$ proves the precision claim. The extra product,
complement, and output arrays change only the constants in the
stacked schedule's state and operation bounds.
\end{proof}

\paragraph{Four-bit input, eight-bit work, two-bit output.}
This is a possible policy for storing the model, computing the DP,
and reporting the answer at a specified maximum tree size, codebook,
and output range. The working precision
is chosen to satisfy \eqref{eq:guarderror} or the conservative
\eqref{eq:guardbits}; it can grow logarithmically with $L+D^2$ while
the recomputation schedule continues to keep only $O(M+D)$ states.
For example, $L\leq16$ and $D\leq4$ give $G\leq57$; eight
significant working bits then give
\[
 |\widehat\phi_i-\phi_i|
 \leq B_y\bigl((256/255)^{57}-1\bigr)<B_y/4,
\]
which is $p_{\rm out}=2$ normalized arithmetic accuracy, assuming
the four-bit coded inputs and centered values decode exactly.
The constants and range of an eight-bit format determine whether it
satisfies that budget. An eight-bit \emph{total} word has fewer than
eight significand bits if it also stores a sign and exponent.
For an output grid with spacing $\Delta_{\rm out}$, choose an
arithmetic budget $\delta_{\rm arith}$ and then round for reporting:
\[
 |\operatorname{Round}_{\Delta_{\rm out}}(\widehat\phi_i)-\phi_i|
       \leq\delta_{\rm arith}+\Delta_{\rm out}/2.
\]
Matching the exact nearest output code additionally needs the exact
value to be farther than $\delta_{\rm arith}$ from a rounding boundary.
The point of the policy is that input, working, and output precisions
serve different purposes; their bit counts need not coincide.
\paragraph{Total bits and dynamic range.}
If one working state occupies $b_{\rm state}$ bits including its
significand, sign, and exponent or scale, its contribution to memory
is $O((M+D)b_{\rm state})$ bits plus indices and bookkeeping.
Exact intermediates such as $2^{-D}$ need not be stored exactly in
an approximate computation. Their magnitude does, however, determine
the range needed by the relative-error model in
Theorem~\ref{prop:guardbits}. A geometric codebook on
$[r_{\min},1]$ bounds that range a priori;
Section~\ref{sec:certificate} replaces the assumption with a check
made during the computation. This finite-precision construction
establishes the stacked midpoint result. Low-bit storage
alone also does not supply an arbitrary model with the compact tree
path-product representation used here.

\paragraph{Forests and leaf pairs.}
The theorem is stated for one tree, and both extensions are short.

\begin{corollary}[A priori budget for forests and squared loss]
\label{cor:apriori-forest}
\begin{enumerate}
\item Let an additive forest have trees of depth at most $D$, $L$
leaves in total, and leaf-value oscillations $B_{y,T}$. Then
\eqref{eq:guarderror} holds with $G=L+D^2+6D+1$ and with $B_y$
replaced by $\sum_TB_{y,T}$.
\item For the squared-loss game of a forest whose leaf values are at
most $A$ in magnitude, the first part applies to the grafted trees of
all tree pairs $T\le T'$. These have depth at most $2D$,
$\sum_{T\le T'}L_TL_{T'}$ leaves in total, and oscillation at most
$2A^2$ each.
\end{enumerate}
\end{corollary}
\begin{proof}
For a forest, accumulate every tree's leaf contributions into the same
positive and negative totals. Each leaf budget in the proof of
Theorem~\ref{prop:guardbits} depends only on its own path, the totals
add at most $L$ rounding steps, and
$\sum_\ell|c_{\ell i}|\le\sum_TB_{y,T}$ because the per-tree bound holds
tree by tree. For squared loss, the pairs of trees $T\le T'$ form the
cover game of $T$ with a copy of $T'$ grafted at every leaf
(Section~\ref{sec:pairfolds}). That tree is normalized and has depth at
most $2D$ and $L_TL_{T'}$ leaves. Its leaf values are the products
$c_\ell c_r$, halved on the diagonal and zero below it when $T=T'$, so
they lie in $[-A^2,A^2]$. Apply the first part to these grafted trees.
\end{proof}

\subsection{A posteriori: a certificate for degree-matched quadrature}
\label{sec:certificate}

\paragraph{Positive evaluation of the fold.}
We certify the stacked scalar fold of Section~\ref{sec:scalar} at the
$q=\lceil d/2\rceil$ Gauss--Legendre nodes $t_j$ with weights $w_j$.
Each feature keeps its cover product $a$ and the complement $1-a$,
maintained by the positive update in the proof of
Theorem~\ref{prop:guardbits}. With binary branch indicators,
the increment $\delta_e$ of \eqref{eq:telescoping} has a closed form
in the old and new factors $B,B'$ of feature $i(e)$:
\[
 \delta_e=
 \begin{cases}
  a\,r_{\rm sib}/(BB') & \text{if the query takes $e$ and every earlier split on $i(e)$,}\\
  -1/\bigl((1-t)B\bigr) & \text{at the first split on $i(e)$ that the query does not take,}\\
  0 & \text{thereafter,}
 \end{cases}
\]
where $a$ is the cover product before $e$ and $r_{\rm sib}$ is the
cover of the sibling edge. No step subtracts nearly equal numbers. The
sign of each multiplier is known in advance, the subtree sum $Q_v$ is
carried as a positive pair $(Q_v^+,Q_v^-)$ split by the sign of the
leaf values, and every contribution is a product of positive
magnitudes added to a positive total $\Phi^+_i$ or $\Phi^-_i$. Each
node is stored as the positive quadruple $(t,1-t,1/(1-t),w)$. The
error of each stored entry enters as an input budget in
\eqref{eq:positiveprecision}; the tables are enclosed below.

\paragraph{The certificate.}
Write $\widehat M_i=\widehat\Phi^+_i+\widehat\Phi^-_i$ for
the computed sum of positive magnitudes contributing to feature $i$.
The certificate bounds the error in their signed difference,
\begin{equation}
 |\widehat\phi_i-\phi_i|\leq \beta_i .
 \label{eq:certificate}
\end{equation}
The bound pays for the term computations, the accumulation into
$\widehat\Phi_i^\pm$, and the absolute mass lost to underflow.
The scalar version can charge every addition to the single
accumulation. The batched GPU implementation reduces independent
partial sums and charges each contribution for the path it takes
through that reduction.

Let $h_i$ be the maximum budget before accumulation, $u$ the rung's
unit roundoff, $\Omega$ the number of partial sums for the query, and
$n_{i\omega}$ a conservative count of the f32 additions for feature $i$
in unit $\omega$. The host uses the following sum of roundoff budgets:
\[
 \sigma_i=h_i u+(1+\max_\omega n_{i\omega})u_{32}+(\Omega+2)u_{64}.
\]
The extra terms cover scaling to f32 and the host sum and magnitude.
For a positive term, the product of the lower rounding factors
is at least $1-\sigma_i$. Thus $\lambda_i=\sigma_i/(1-\sigma_i)$
bounds the relative arithmetic error used with the computed magnitude.
The host refuses the bound if this denominator is nonpositive.
It forms, with conservative rounding, the radius
\[
 \beta_i=\lambda_i\widehat M_i+
 (1+\lambda_i)R_i+2u_{64}|\widehat\phi_i|,\qquad
 R_i=2N_{\rm ev}\epsilon_{\rm ev}
     +4u_{\min,32}\sum_\omega n_{i\omega}.
\]
Here $u_{\min,32}$ is the smallest normal f32 number. The final
term in the radius covers the signed subtraction. The relative
budget uses the largest local count because each contribution
passes through only one local sum. The absolute budget for
flushed terms uses the sum of the counts because each work unit
can lose some mass. This distinction matters when the pair
traversal is split across many GPU work units.

\paragraph{Range, and hardware that flushes to zero.}
The relative-error model fails at both ends of the exponent range, and
graphics hardware need not report either failure. The range checks
flag observed nonfinite results and invalid path factors. The native
kernel also flags a cover product below its smallest normal number
$u_{\min}$. A branch with zero reaching mass due to a structural zero
cover can be pruned directly. The CPU stops its traversal on a hard
failure. On the GPU, a hard failure sets a flag that stays set for the
rest of the invocation. The shader uses \texttt{select} to substitute
one for a rejected divisor before division and safe operands that yield
zero for an out-of-range scaled contribution before \texttt{ldexp}.
The traversal continues, and the host rejects the query if any of its
lanes reports a hard failure.

For a query without a hard failure, a nonzero prefix mass, leaf term,
edge multiplier, or contribution that rounds below $u_{\min}$ in the
native kernel is an \emph{underflow event}, including a product that
rounds all the way to zero. The kernel sets the value to zero, prunes
the subtree below a vanished prefix mass, and counts the event.
At a fixed node the leaf masses below $v$ sum to $P_v$, and
$|g_{vi}|\leq\max(t^{-1},(1-t)^{-1})$, so by the telescoping in
\eqref{eq:telescoping} a pruned subtree removes at most
$2w\max(t^{-1},(1-t)^{-1})\,y_{\max}P_v$ from any feature. The other
events drop a single term below $u_{\min}$ times at most $y_{\max}$.
Each event is therefore charged
\[
 \epsilon_{\rm ev}=4u_{\min}\max\{1,y_{\max}\}
 \max\Bigl\{1,\max_j w_j\max\bigl(t_j^{-1},(1-t_j)^{-1}\bigr)\Bigr\}.
\]
As noted in the introduction, GPUs may flush subnormals silently: 
the Apple M3 Pro GPU flushed the single-precision product
$10^{-20}\times10^{-20}$ to zero. A first version that rejected only
nonzero values below the normal range therefore certified, on the M3, a
128-split chain that a software rasterizer keeping subnormals rejected;
the values were correct, but a flushed mass cannot be told from an
exact zero, so the certificate did not cover them. Charging every event
below the normal range, kept or flushed, makes the certificate
independent of the hardware. 

On the underflow chain of Section~\ref{sec:underflow}, the certified
kernel computed the same zeros as shapiq and counted the same 64
events. Charging them gave a radius of $8.8\times10^{-267}$, which
contains the exact values, and the kernel returned the query as
undecided rather than certifying a decision. That is the contract:
the answer is not useful, but it is not wrong. Deciding this query
needs a rung with an extended exponent, such as the f32x format of the
GPU kernels (Section~\ref{sec:ladder}) or a scaled-exponent f64. We
have not built that rung on the CPU. On 50 chains of 256 splits at
256 features, the forest loss kernel charged $3.2\times10^{8}$ such
events across 16 queries and certified all 16 decisions.

\paragraph{Hypotheses.}
The radius rests on four hypotheses about the arithmetic. An
implementation is a certificate only to the extent that it meets them.
\begin{enumerate}
\item[(H1)] \emph{Enclosed tables.} Each quadrature entry must lie within a
known relative error of the true Gauss--Legendre value. We bracket
every node by an exact sign change of the Legendre polynomial $P_q$ on
a dyadic interval of width $2^{-128}$, so the $q$ disjoint brackets
hold the $q$ roots. We evaluate each weight exactly at a bracket end
and widen it by a Lipschitz term, using
$\max_{[-1,1]}|P_q'|=q(q+1)/2$ and
$\max_{[-1,1]}|P_q''|=(q-1)q(q+1)(q+2)/8$. Every stored entry is then
proved to lie within $8u_{64}$ of its true value, or the table is
refused. This fixes the input budgets.
\item[(H2)] \emph{Operation-specific budgets.} An operation's budget is the
number of roundings that covers its stated accuracy on the target.
IEEE double precision on the CPU rounds every operation correctly.
WGSL requires addition and multiplication to be correctly rounded,
which it defines as returning either neighbouring representable value.
The GPU budgets therefore use the units $u_{32}=2^{-23}$ and
$u_{16}=2^{-10}$, twice the round-to-nearest units. WGSL allows
$2.5$\,ULP for division with the divisor in $[2^{-126},2^{126}]$ for
f32 and $[2^{-14},2^{14}]$ for f16, and lets a conversion to a
narrower float return either neighbouring value \citep{wgsl2026}. Our
kernels therefore charge five roundings per division and two per
conversion to f16. The native GPU kernel checks divisor factors against
$[u_{\min},2]$ before use. The upper limit leaves room for rounding.
The extended-range kernel checks normalized significands before use.
Both guards supply an in-range divisor to the division itself.
\item[(H3)] \emph{Complete range classification}, as above, applied at
every rung, on inputs that are normal numbers of the rung's format.
WGSL may flush subnormal inputs \citep{wgsl2026}, so a rung declines
every query of a model whose nonzero covers, leaf values, or table
entries fall outside its normal range.
\item[(H4)] \emph{Evaluation order.} WGSL lets an implementation reorder
operations, and fuse them only when the result is at least as
accurate \citep{wgsl2026}. Positive products keep their budget in any
order, and fusion only removes roundings. Sums are budgeted in the
order written, which assumes no reassociation across statements. Our
harness does not check this. A portable certificate would budget each
sum by its number of terms instead.
\end{enumerate}

\begin{theorem}[A posteriori certificate]
\label{thm:certificate}
Let a rung evaluate the stacked fold of Section~\ref{sec:scalar} at the
$q=\lceil d/2\rceil$ Gauss--Legendre nodes by the positive evaluation
above, and suppose (H1)--(H4) hold. If the rung reports no hard
failure, then \eqref{eq:certificate} holds for every feature $i$, where
$\phi_i$ is the exact path-dependent Shapley value and $\beta_i$ is the
radius defined above.
\end{theorem}
\begin{proof}
The degree-matched rule integrates every leaf contribution exactly
(Section~\ref{sec:pathfactors}), so the exact quadrature sum is
$\phi_i$. By (H3), every operand and result of the evaluation was
either a normal number of the rung's format or classified as an event.
Each event removed at most $\epsilon_{\rm ev}$ from any feature, and
the absolute part $R_i$ of the radius charges them all. On the
retained terms the relative-error model holds. By (H1) the stored
nodes and weights enter with bounded input budgets, by (H2) each
operation adds the stated number of roundings, and
\eqref{eq:positiveprecision} bounds the relative error of every
positive term by its budget. By (H4) each accumulation is charged with
the count of additions it actually performs. Hence each computed
positive total lies within relative error $\lambda_i$ of the exact
total of its retained terms. The difference of the two totals is
therefore within $\lambda_i\widehat M_i+(1+\lambda_i)R_i$ of $\phi_i$
before the final subtraction, whose rounding the last term of
$\beta_i$ covers.
\end{proof}

\begin{corollary}[Groups of trees and tree pairs]
\label{cor:certificate-groups}
Let a forest be folded in groups $\kappa=1,\ldots,K$, each certified by
Theorem~\ref{thm:certificate} with values $\widehat\phi^{(\kappa)}_i$ and radii
$\beta^{(\kappa)}_i$. If the host forms $\widehat\phi_i$ by adding the
$\widehat\phi^{(\kappa)}_i$ in binary64, then
\[
 |\widehat\phi_i-\phi_i|\le\sum_\kappa\beta^{(\kappa)}_i
   +\gamma_{K-1}\sum_\kappa|\widehat\phi^{(\kappa)}_i|,
 \qquad \gamma_n=\frac{nu_{64}}{1-nu_{64}}.
\]
The same holds for the tree-pair groups of the squared loss, with the
pair fold of Section~\ref{sec:pairfolds} in place of the leaf fold.
\end{corollary}
\begin{proof}
The exact attribution is the sum of the groups' exact attributions.
Each group contributes at most $\beta^{(\kappa)}_i$, and recursive summation of
$K$ numbers in binary64 adds at most $\gamma_{K-1}\sum_\kappa|\widehat\phi^{(\kappa)}_i|$.
For pairs, the pair fold evaluates the same edge recurrence on the
grafted tree of Corollary~\ref{cor:apriori-forest}, so the theorem
applies to each tree-pair group unchanged.
\end{proof}

\paragraph{Certifying the decision.}
A query's answer is accepted at a rung when the decision it supports
is certified, not when every digit is. A decision is a predicate on
the attribution vector. It is certified when it holds for every vector
in the box $\{\phi:|\phi_i-\widehat\phi_i|\leq\beta_i\}$. The robot of
the introduction compares two signed readings, and its dispatch to $A$
is certified when
\begin{equation}
 \widehat\phi_A-\widehat\phi_B>\beta_A+\beta_B .
 \label{eq:pairwise}
\end{equation}
With the computed readings equal to the displayed exact values,
the sum of the radii must be below their separation, about $0.002833$. A rounding certificate for the fixed eight-node
functional alone can certify the reversed order of its answers.
The second predicate we use is a top-$k$ decision by magnitude. Order
the features by $|\widehat\phi_i|$. Require $|\widehat\phi_i|>\beta_i$
for each of the first $k$, so that their signs are known; an
attribution with $\widehat\phi_i=\beta_i=0$ is known to be zero. When
$k<M$, also require
$\min_{\rm top}(|\widehat\phi_i|-\beta_i)>\max_{\rm rest}(|\widehat\phi_j|+\beta_j)$,
so that the set is known. With $k=M$ every sign is certified. Our
harness implements the top-$k$ test; \eqref{eq:pairwise} is the same
computation on two coordinates.

\subsection{Certifying an approximation: smaller rules and pruned subtrees}
\label{sec:cpu-streamstrap}

\citet{mohammadi2026quadrashap} choose a quadrature order for a
prescribed integration tolerance in exact arithmetic. Here the
test uses the actual decision margin and includes the arithmetic
error. The same test can also account for pruning.

The arithmetic certificate can be extended to cover a cheaper
approximation to the same game. If a computation has arithmetic
radius $r_i$ and the approximation has error at most $\Delta_i$,
we test the intervals with outward-rounded radii $r_i+\Delta_i$.
The test requires both the signs and the membership of the four
largest-magnitude attributions to be separated by the intervals.
On rejection we recompute on the original model at degree-matched
order. The full-order answer is also subject to the test and can
return an undecided result. Previous queries determine which cheap
attempt to try next. They supply no part of its certificate.

\paragraph{Bounding a smaller quadrature rule.}
For feature $i$, write its diagonal marginal integrand as
$\sum_{k=0}^n b_k B_{nk}(t)$, where $n$ is the number of active
features other than $i$ across the model and
$B_{nk}(t)=\binom nk t^k(1-t)^{n-k}$. Each $b_k$ is the average
marginal over masks of size $k$. A payoff range of width $R$ bounds
$|b_k|$ by $R$. The absolute truncation error of a $q$-node rule is
therefore bounded by
\begin{equation}
 R\sum_{k=0}^n\left|
     \frac{1}{n+1}-\sum_{j=1}^q w_j B_{nk}(t_j)
   \right|.
 \label{eq:bernstein-order-radius}
\end{equation}
This bound uses enclosed nodes and weights and can be prepared once
per tree. It applies even when the rule's degree guarantee fails.
For a normalized cover tree, the first-order payoff range lies
between its least and greatest leaf values. For half squared loss,
if $A$ is the greatest absolute leaf residual, the loss lies in
$[0,A^2/2]$. The proof uses the cover normalization and the stored
model. It does not require a margin predicted in advance for any
particular query.

\paragraph{Bounding a subtree replacement.}
For a query with $m$ distinct disagreeing features on the prefix
to a subtree, let $a$ be the product of its prefix covers for those
features, including repeated splits. The expected mass of that
prefix at reveal probability $t$ is at most $a(1-t)^m$. For a
Shapley marginal, fixing the target feature to its two possible
reveal states gives an integrated sum of the two prefix bounds of
at most $2a/(m+1)$. If the target is one of the disagreeing features,
one probability is zero and the other integrates to at most
$a/m\le 2a/(m+1)$. In the first-order game, replace the subtree by
the rounded midpoint of its leaf-value range. Multiply the mass
bound by the greatest deviation from the stored midpoint. In the
loss game, replace the subtree by a zero-residual leaf. This skips
all pair terms incident to the replaced leaves. If their absolute
residuals are bounded by $A_v$, then $AA_v$ times the mass bound
covers the loss, since half squared loss is $A$-Lipschitz on the
residual interval $[-A,A]$. Sum the bounds for disjoint replacements.
This accounts for errors in the original game even though the
traversal evaluates a modified tree.

\subsection{Certificates of the subset table and of the midpoint rung}
\label{sec:tablecert}

The table carries its own certificate in the arithmetic model of
Section~\ref{sec:certificate}. Each entry is kept as two positive sums,
$W_U=P_U-N_U$, and $W_U$ itself is never formed. A subset value has a
known sign and a relative error counted in roundings. The factor
$f$ is a sum of nonnegative terms. A hot $d=1-a$ is a subtraction
whose error is bounded relative to its computed value. The
attribution term expands into four sign-definite products and is
accumulated into positive and negative totals per leaf, per tree,
per node and over nodes. The factor $|1-2t|$ is formed from the stored
$t$ and $1-t$ with their input errors charged, and at the middle node
of an odd rule it is exactly zero. Since the rule is exact at the
shallow pairs' order, the radius covers only rounding. A query
whose scalar range bounds cannot exclude underflow or overflow fails
closed and replays the table's pairs on the pair kernel. The cover
products are formed once, when the table is built. A product that is
zero because one of its covers is zero is a structural zero and is
exact. A product of positive covers that falls below the normal range
is not: it has no relative error bound, and taken as zero it would
drop a term whose loss no radius covers. Such a model sends every
query to the pair kernel. On a chain of 45 splits on one feature with
covers $2^{-24}$ leading to a leaf of value $2^{120}$, plus a constant
tree, the table now declines, the pair kernel declines, the block
kernel reports a hard failure, and the midpoint rung answers zero with
a radius of $3.2\times10^{-248}$ around the exact
$-2^{-960}-2^{-1921}$: undecided, but valid.

\paragraph{The midpoint rung answers within a stated range.}
The table can fail closed, and so can the pair kernel when a range
check fails on a constant it cannot bound. Behind both sits midpoint
recovery (Section~\ref{sec:midpoint}) applied to each leaf pair of the
failed tree-pair group. It uses no quadrature, and every operation
multiplies or adds nonnegative numbers. In double precision with
subnormals, an operation that leaves the normal range carries an
absolute error of at most $2^{-1075}$, which is charged to the radius
times the largest factor it can meet later, at most $2^{s+3}$. Overflow
needs a range condition: finite single-precision leaf values, so that
$|c_\ell c_r|\le2^{256}$, at most 960 features in any leaf-pair union,
at most $2^{32}$ leaves, and depth at most 1024. Then the coefficients
stay below $2^{960}$, every final weight is at most one, every
contribution is below $2^{256}$, the sums below $2^{320}$ and the
underflow charges below $2^{244}$, so every value and radius is finite.
Within this range the rung returns a valid radius for every query.
Outside it, the code can report a hard failure for a nonfinite value or
radius, and the query leaves with no decision. A query can still be
undecided, but it cannot leave the ladder with an invalid bound. In
Figure~\ref{fig:streamstrap} this rung plays the part of the exact
midpoint rung, in f64 with its own certificate. Like Q-SHAP, it does
no folding across pairs, so it serves as a fallback
(Section~\ref{sec:forestloss} reports its cost).

\FloatBarrier
\section{Streaming certification}
\label{sec:streaming}

Section~\ref{sec:certification} certifies one computation. This section
strings computations into ladders. A query enters on a cheap rung and
moves up until its decision is certified or the last rung declares it
undecided. Every rung carries its own certificate, so the order of the
rungs affects cost and never correctness.

Rigorous computation on GPUs is not new. Interval arithmetic has been
implemented in CUDA \citep{collange2012interval}, interval
branch-and-bound runs on GPUs \citep{bagoczki2017parallel}, a set-based
ODE solver runs inside a single GPU kernel \citep{auer2026setbased}, and
a recent computer-assisted proof bounds the rounding error of every GPU
operation, with an absolute term of $2^{-1074}$ per product
\citep{douglas2026calabiyau}. These certify a computation. Here the
certificate decides, query by query, whether an answer is released; a
query that fails is replayed on another rung, possibly on another
device; and StreamPass keeps the certificate's metadata through device
passes that reorder sums. Explanation libraries can certify in the same
way. The fixed eight-node rule of Section~\ref{sec:fixedquadrature}
shows what happens when they do not.

\subsection{StreamStrap: rungs of precision, order and pruning}
\label{sec:ladder}

\paragraph{What was known.}
Streamstrapping \citep{guha2009streamstrap} was introduced for
one-pass summarization. An algorithm runs under a guess, and when the
guess is shown to be wrong it is replayed under a revised guess, with
a summary of the prefix serving as proxy input for the data already
seen. Correctness never depends on the guess being right; only the
cost does.

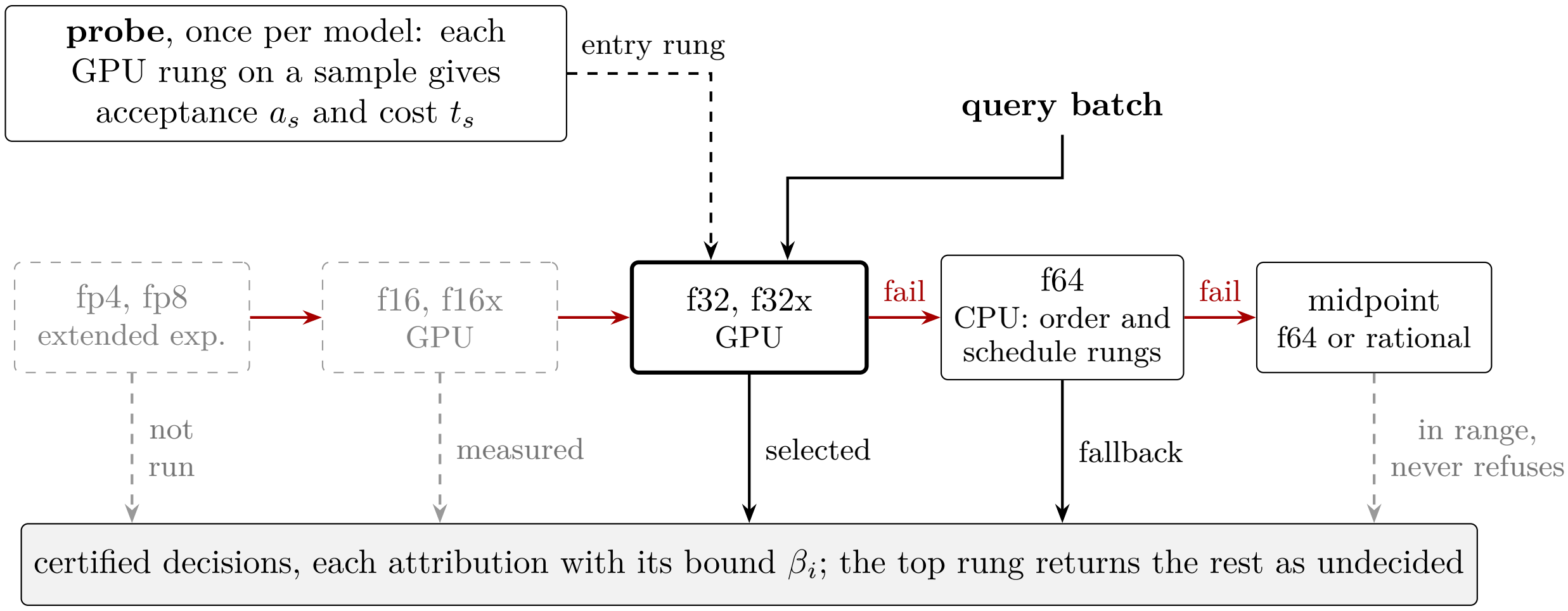
\begin{figure}[tbp]
\centering
\begin{tikzpicture}[
  font=\small,
  rung/.style={draw, rounded corners=2pt, minimum width=2.45cm,
               minimum height=1.15cm, align=center, fill=white},
  skip/.style={rung, dashed, text=black!50, draw=black!40},
  flow/.style={-{Stealth[length=2mm]}, thick},
  esc/.style={-{Stealth[length=2mm]}, thick, red!65!black},
  lab/.style={font=\footnotesize, align=center},
]
\node[skip] (r1) {fp4, fp8\\[-1pt]\footnotesize extended exp.};
\node[skip, right=0.75cm of r1] (r2) {f16, f16x\\[-1pt]\footnotesize GPU};
\node[rung, right=0.75cm of r2, very thick] (r3) {f32, f32x\\[-1pt]\footnotesize GPU};
\node[rung, right=0.75cm of r3] (r4) {f64\\[-1pt]\footnotesize CPU: order and\\[-2pt]\footnotesize schedule rungs};
\node[rung, right=0.75cm of r4] (r5) {midpoint\\[-1pt]\footnotesize f64 or rational};
\foreach \a/\b in {r1/r2,r2/r3,r3/r4,r4/r5}
  \draw[esc] (\a) -- (\b);
\node[lab, text=red!65!black, above=1pt of $(r3.east)!0.5!(r4.west)$] {fail};
\node[lab, text=red!65!black, above=1pt of $(r4.east)!0.5!(r5.west)$] {fail};

\node[draw, fill=black!5, rounded corners=2pt, minimum height=0.85cm,
      minimum width=15.05cm, align=center, below=1.55cm of r3]
      (out) {certified decisions, each attribution with its bound $\beta_i$;
      the top rung returns the rest as undecided};
\foreach \r in {r3,r4}
  \draw[flow] (\r.south) -- (\r.south |- out.north);
\foreach \r in {r1,r2,r5}
  \draw[flow, black!40, dashed] (\r.south) -- (\r.south |- out.north);
\node[lab, right=1pt, text=black!55] at ($(r1.south)!0.5!(r1.south |- out.north)$) {not\\run};
\node[lab, right=1pt, text=black!55] at ($(r2.south)!0.5!(r2.south |- out.north)$) {measured};
\node[lab, right=1pt] at ($(r3.south)!0.5!(r3.south |- out.north)$) {selected};
\node[lab, right=1pt] at ($(r4.south)!0.5!(r4.south |- out.north)$) {fallback};
\node[lab, right=1pt, text=black!55] at ($(r5.south)!0.5!(r5.south |- out.north)$) {in range,\\never refuses};

\node[draw, rounded corners=2pt, align=center, text width=5.6cm,
      above=1.25cm of $(r1.north)!0.5!(r2.north)$] (probe)
      {\textbf{probe}, once per model: each GPU rung on a sample
       gives acceptance $a_s$ and cost $t_s$};
\node[align=center, above=1.25cm of r4] (batch) {\textbf{query batch}};
\draw[flow] (batch.south) |- ++(0,-0.45) -| ([xshift=4mm]r3.north);
\draw[flow, dashed] (probe.east) -| ([xshift=-4mm]r3.north)
  node[lab, pos=0.3, above] {entry rung};
\end{tikzpicture}
\caption{StreamStrap for explanations. One probe per model estimates
the cost and acceptance of each GPU rung. Rejected queries move to
the next selected rung. Each accepted decision carries its bound.
Within the f64 rung, quadrature order and evaluation schedule form
further rungs (Figures~\ref{fig:ladders-first} and~\ref{fig:ladders-loss}). The midpoint rung answers
every query within its stated range, in f64 with an absolute underflow
charge, or in exact rational arithmetic. The 4- and 8-bit formats were outside the
measured implementation.}
\label{fig:streamstrap}
\end{figure}

\paragraph{What changes for explanations.}
The four elements map as follows.
\begin{center}
\small
\begin{tabular}{@{}>{\raggedright\arraybackslash}p{3.3cm}>{\raggedright\arraybackslash}p{4.6cm}>{\raggedright\arraybackslash}p{6.8cm}@{}}
\toprule
& Streamstrapping \citep{guha2009streamstrap} & Here \\
\midrule
Guess & a value the algorithm depends on & an arithmetic format, quadrature order or schedule \\
Evidence of a wrong guess & the run under the guess fails & a hard range failure, or a decision \eqref{eq:certificate} does not certify \\
Replay & under a revised guess & the same query on the next rung \\
Proxy input & a summary of the prefix & the failed queries and the model \\
\bottomrule
\end{tabular}
\end{center}
Queries are independent, so the proxy input needs no summary, and
replay alone would be an ordinary retry. What is new is that every
answer leaving the ladder carries the certificate of the rung that
produced it. An answer accepted on a cheap rung is therefore final,
with no recheck, and the output contract is the same whichever rung
answered. A rung may be as aggressive as it likes, with fewer bits, a
narrower exponent, or hardware that flushes subnormals, without putting
correctness at risk. The top rung is a rung like any other: the CPU
fallback applies the same range classification and the same acceptance
test, and a query it cannot certify is returned as undecided. An
undecided answer is part of the contract: it tells the agent to
escalate. Figure~\ref{fig:streamstrap} shows the ladder.

\paragraph{GPU work units.}
On the GPU a rung is a batch of independent work units. For pairs, a
unit owns one query, one quadrature node and a block of outer leaves,
with blocks sized from an estimate of the inner nodes each outer leaf
can reach under the rank rule of Section~\ref{sec:pairfolds}. Each unit
follows paths with its own $O(M+D)$ traversal state and accumulates a
vector of partial answers, so a batch of $B$ queries with $\Omega$ units per
query holds $O(B\Omega M)$ partial-output words. The host merges the vectors
and tests the certificate; StreamPass (Section~\ref{sec:streampass})
folds them on the device instead.

\paragraph{Choosing the entry rung.}
A probe estimates the cost of each GPU entry format. It measures
the acceptance share $a_s$ and cost per query $t_s$ of each rung.
With $b$ the rung with the best acceptance on the probe, it
uses the cost estimate
$t_s+(1-a_s)\bigl(t_b+(1-a_b)t_{\rm cpu}\bigr)$
for entering at $s$ and then trying $b$. Entering directly at $b$
only incurs its own cost and the estimated CPU fallback cost.
The probe uses the measured acceptance of $b$ as a proxy for
its acceptance conditional on failure at $s$. Bit
width is a poor proxy for this cost. A narrower format may fail on
range, and on our GPU the extended-range f32x was faster than native
f32 on deep chains, where native f32 recorded many underflow events.
On a GPU a small probe pass costs nearly as much as a full pass, so we
probe once per model and reuse the choice for every batch.

\paragraph{Open ends.}
The ladder is open at both ends. Below 16 bits, 8- and 4-bit formats can serve as
rungs whenever the certificate can be computed for them.
Theorem~\ref{prop:guardbits} indicates where they can pay: on
shallow trees read at coarse output precision, or on decisions with
wide margins. With an exponent field as narrow as those of the 8-bit
formats, the prefix masses of a depth-10 tree leave the normal range
within a few levels, so such rungs need an extended exponent of the
kind f16x and f32x carry. We did not implement them. Above 64 bits,
exact rational arithmetic in the midpoint recomputation of
Section~\ref{sec:midpoint}, or a wider format such as binary128 where
its certificate suffices, is the final rung. Exact arithmetic can
also identify ties. The measured Metal sweeps below completed
without calling that rung.

On the CPU, the lower-order and pruning certificates of
Section~\ref{sec:cpu-streamstrap} form rungs of the same kind, through
two different mechanisms. In the \emph{adaptive worker policy}, each
worker moves toward a more conservative order or pruning budget after a
rejection and tries a cheaper setting after consecutive successful
steps; Section~\ref{sec:loss-chainsweep} measures it on single chains.
The \emph{nested Fej\'er ladder} of Section~\ref{sec:scheduleladder}
instead tries smaller rules for every query and escalates on
rejection; it is the one used on forests
(Figures~\ref{fig:ladders-first} and~\ref{fig:ladders-loss}). The pruning selector stores prefix records once, and each
pruning worker keeps a mutable copy of the tree with reversible
edits. The traversal workspace bound in
Section~\ref{sec:midpointpairs} excludes this additional
preparation and the worker model copies. Lower order and pruning
are separate methods in the comparisons below.

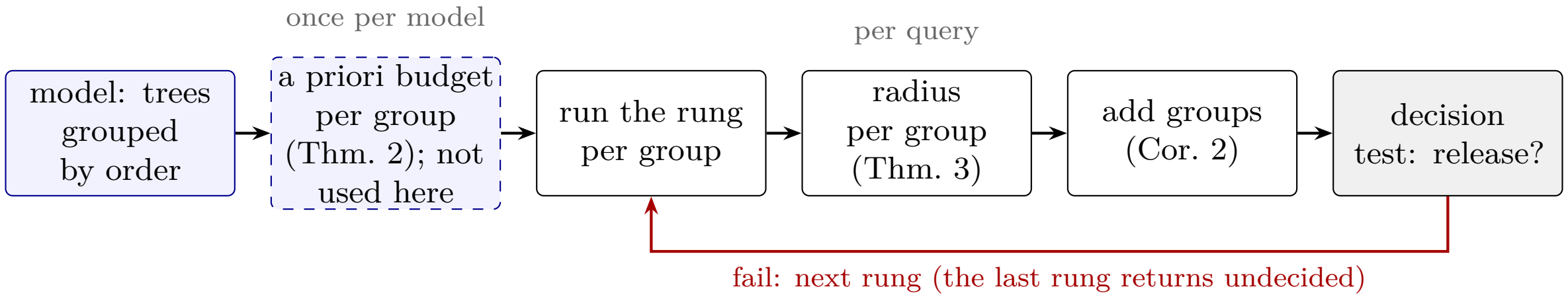
\begin{figure}[tbp]
\centering
\begin{tikzpicture}[
  font=\footnotesize,
  box/.style={draw, rounded corners=2pt, align=center, text width=2.15cm,
              minimum height=1.25cm, fill=white, inner sep=2pt},
  model/.style={box, fill=blue!5, draw=blue!55!black},
  flow/.style={-{Stealth[length=1.8mm]}, thick},
  esc/.style={-{Stealth[length=1.8mm]}, thick, red!65!black},
]
\node[model] (m) {model: trees grouped by order};
\node[model, dashed, right=0.35cm of m] (ap) {a priori budget per group (Thm.~\ref{prop:guardbits}); not used here};
\node[box, right=0.35cm of ap] (run) {run the rung per group};
\node[box, right=0.35cm of run] (post) {radius per group (Thm.~\ref{thm:certificate})};
\node[box, right=0.35cm of post] (sum) {add groups (Cor.~\ref{cor:certificate-groups})};
\node[box, right=0.35cm of sum, fill=black!6] (dec) {decision test: release?};
\draw[flow] (m) -- (ap);
\draw[flow] (ap) -- node[above, font=\scriptsize] {} (run);
\draw[flow] (run) -- (post);
\draw[flow] (post) -- (sum);
\draw[flow] (sum) -- (dec);
\draw[esc] (dec.south) -- ++(0,-0.55) -| node[pos=0.25, below, font=\scriptsize, text=red!65!black]
  {fail: next rung (the last rung returns undecided)} (run.south);
\node[above=0.12cm of ap, font=\scriptsize, text=black!60] {once per model};
\node[above=0.12cm of post, font=\scriptsize, text=black!60] {per query};
\end{tikzpicture}
\caption{How the two bounds combine on a ladder. The a priori budget
is computed once per model and says which rungs could succeed; the a
posteriori radius is computed per query and group, the group radii
add, and the decision test releases the answer or escalates the query.
The a priori step (dashed) was not used in the measured runs.}
\label{fig:combine}
\end{figure}

\paragraph{Combining the a priori and a posteriori bounds.}
The two bounds of Section~\ref{sec:certification} play different parts
on a ladder (Figure~\ref{fig:combine}). The a priori budget depends only
on the model. Before any query arrives, it says which formats could
certify a group of trees at a given output precision, and so which
rungs are worth entering. The a posteriori radius depends on the query.
It decides, group by group, whether the answer just computed stands.
The radii of the groups add (Corollary~\ref{cor:certificate-groups}),
and the decision test is applied to the sum. A query that fails moves
to the next rung. In our implementation the probe alone chooses the
entry rung; the a priori budget is not yet used to exclude rungs.

\subsection{Schedule ladders for squared loss}
\label{sec:scheduleladder}

The subset table and the pair kernel are both certified, so the choice between them affects cost
and memory but not correctness. For each threshold $P$, the trees
whose paths carry at most $P$ distinct features go to the table and
every tree pair involving another tree goes to the pair kernel. The
estimate of time per query adds the table's subset work to the pair
kernel's node evaluations for the remaining pairs. $P=0$, meaning no
table, is always a candidate. The fastest threshold whose table fits a
memory budget is built; if it fits in neither layout below, the next
fastest is tried. The table can be held one copy per
worker, each worker explaining its own queries, or as one shared copy
for all workers, which explain one query at a time. Per-worker copies
are used when they fit and every worker has a query. In the shared
layout the first pass gathers instead of scattering. A fixed index
lists the contributions to each entry in leaf order, and workers fill
disjoint ranges of entries, recomputing each subset value with the same
products. The second pass only reads the table, with workers taking
whole trees. The values and radii are bitwise those of the per-worker
layout (Section~\ref{sec:forestloss} reports both).

\paragraph{The schedules in order.}
Figure~\ref{fig:ladders-loss}b shows this ladder as measured. The table
and the pair kernel split the tree pairs of a query between them. A part
moves down only when its rung fails closed: a table pass whose range
bounds cannot exclude underflow or overflow replays its pairs on the
pair kernel (Section~\ref{sec:tablecert}), a pair-kernel group whose
range check fails is recomputed by the block kernel, and a hard failure
sends the group to the midpoint rung. The parts are added with their
radii (Corollary~\ref{cor:certificate-groups}), and the decision test is
applied once to the sum; a query that does not certify is returned
undecided. Correctness is fixed throughout; the choices trade memory
for time.
\begin{center}
\small
\begin{tabular}{@{}lll@{}}
\toprule
Schedule & Live memory & Work per query \\
\midrule
Subset table, one per worker & table entries per worker & $\sum_\ell2^{|J_\ell|}$ per node \\
Subset table, shared & one table and its index & as above; all cores on one query \\
Pair kernel, grouped by order & $O(M+qD)$ per worker & $\sum_{A\le B}L_A|T_B|q_{AB}$ \\
Midpoint rung & $O(M+D)$ & $\sum_{\text{pairs}}|J_\ell\cup J_r|^2$; never refuses in range \\
\bottomrule
\end{tabular}
\end{center}
\paragraph{The order ladder.}
The Fej\'er ladder (Figure~\ref{fig:ladders-loss}a) is a separate
certified method on the pair kernel alone, without the table. Tree pairs
that need at most eight Gauss nodes are folded exactly at their own
orders. The remaining pairs are evaluated together at nested Fej\'er
rules of 7, 15, 31, \ldots\ nodes, up to the largest Gauss order among
them, each rung adding only its new nodes; in our runs the largest rung
had 63 nodes. The truncation of each
tree pair is bounded by \eqref{eq:bernstein-order-radius}, using the
range of its pair payoff and degree $|F_A\cup F_B|-1$, where $F_A$ is
the set of features used by tree $A$. The pair payoff depends only on
the features in $F_A\cup F_B$, so at this degree each Bernstein
coefficient is an average of its marginals and lies within its range.
A smaller degree, such as the largest leaf-pair union minus one, also
bounds the polynomial, but its Bernstein coefficients are not such
averages and the bound does not transfer to them. The query is accepted
at the first rung that certifies its decision. Otherwise the Fej\'er
values are discarded and those pairs are folded at their Gauss orders,
grouped by order; a query that still does not certify is returned
undecided.

\subsection{StreamPass for device-resident pair reduction}
\label{sec:streampass}
\begin{figure}[!htbp]
\centering
\begin{tikzpicture}[
  font=\footnotesize,
  step/.style={draw=black!70, rounded corners=2pt, text width=#1,
     minimum height=10mm, align=center, inner sep=3pt},
  state/.style={step=#1, fill=blue!5, draw=blue!55!black},
  flow/.style={-{Stealth[length=2mm]}, thick, black!75},
  repeat/.style={flow, blue!55!black},
]
\node[step=2cm] (front) {Pixel front $j$};
\node[step=3.1cm, right=6mm of front] (render)
  {Test membership\\and peel depth};
\node[state=3.25cm, right=6mm of render] (depth)
  {Update device depth\\and stencil};
\node[step=2.1cm, right=6mm of depth] (image) {Finished image};
\node[anchor=south west, font=\small\bfseries] at ([yshift=3mm]front.north west)
  {(a) I3D constructive solid geometry};
\draw[flow] (front) -- (render);
\draw[flow] (render) -- (depth);
\draw[flow] (depth) -- (image);
\draw[repeat] (depth.south) -- ++(0,-5mm) coordinate (top-return)
  -- (top-return -| front.south)
  node[midway, below, font=\scriptsize] {Advance unresolved pixels, reuse graphics buffers}
  -- (front.south);

\node[step=2cm, below=28mm of front] (slice) {Outer-leaf slice $j$};
\node[step=3.1cm, right=6mm of slice] (pairs)
  {Evaluate pairs\\at quadrature nodes};
\node[state=3.25cm, right=6mm of pairs] (fold)
  {Fold into device totals\\and error metadata};
\node[step=2.1cm, right=6mm of fold] (read) {Final readback\\and certificate};
\node[anchor=south west, font=\small\bfseries] at ([yshift=3mm]slice.north west)
  {(b) StreamPass for squared loss};
\draw[flow] (slice) -- (pairs);
\draw[flow] (pairs) -- (fold);
\draw[flow] (fold) -- (read);
\draw[repeat] (fold.south) -- ++(0,-5mm) coordinate (bottom-return)
  -- (bottom-return -| slice.south)
  node[midway, below, font=\scriptsize] {Advance to slice $j+1$, reuse the partial buffer}
  -- (slice.south);
\end{tikzpicture}
\caption{More passes through the same device reuse a bounded set
of buffers. In I3D, the depth and stencil buffers retain progress
while another pass advances the unresolved pixels. In StreamPass,
each slice adds to the same small per-query accumulator. The
device sends that accumulator and its error metadata after the
last slice. StreamStrap in Figure~\ref{fig:streamstrap} addresses
which arithmetic to try and which queries to replay.}
\label{fig:streampass}
\end{figure}
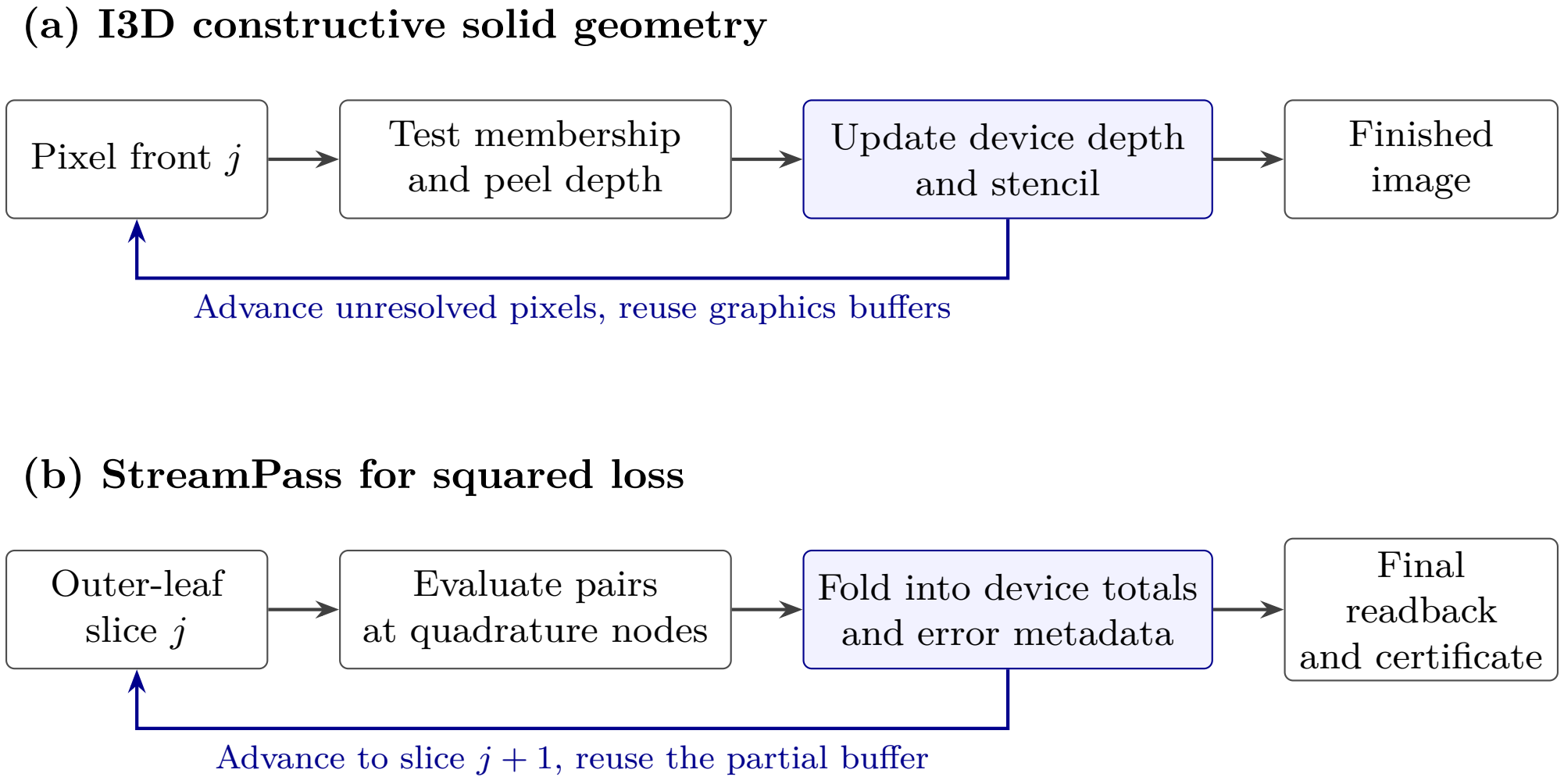

This subsection concerns how the certificate survives a reduction that reorders
sums across device passes.
\citet{guha2003twosided} used successive graphics passes to maintain
the state of a constructive solid geometry sweep on the GPU. The
intermediate depth and mask images could stay on the device. The
same scheduling principle applies to leaf-pair contributions.
Intermediate vectors update the running attribution and its bound.
Only the final per-query accumulators and bound metadata cross the
device boundary. Figure~\ref{fig:streampass} shows the common pass
structure and the state kept on the device.

PairPass prepares a sorted feature record for each original leaf,
using $O(LD)$ model words. A work item owns a query and an outer
leaf. It merges that record with the records of later leaves and
evaluates their shared-mask factors at the assigned quadrature
nodes. The diagonal is included once with half weight. The host
submits slices of outer leaves and, when needed, subsets of the
quadrature nodes within a slice. Each slice finishes with a second
shader that folds its partial vectors into the device-resident
query totals. The next slice reuses the same partial buffers. After
the last slice in a query chunk, the host reads the totals, tests
the certificate, and retries the rejected queries with the certified
f64 CPU kernel. The pair enumeration and required degree stay the
same under this change in scheduling.

The reduction preserves the positive and negative sums separately.
Merging two nonempty sums charges a rounding step along the longer
arithmetic path and retains the total addition count. This count
enters the range allowance. The reducer also accumulates underflow
events and propagates hard failure flags. The host withholds a
certificate if the metadata saturates or the arithmetic is flagged.
This accounting lets the device reduction change the addition order
while retaining an error allowance for the final decision.

With $B$ queries per chunk, $H$ outer leaves per slice, and $M$
features, keeping and reading every outer-leaf partial would use
$O(BLM)$ words. Folding in place reduces partial and staging
storage to $O(B(H+1)M)$ words and readback to $O(BM)$.

\subsection{What an implementation checks, and what was measured}
\label{sec:ladders-used}

A failed hypothesis that is detected at run time fails closed: the
query moves up the ladder, and the top rung returns it as undecided
rather than accepting it. The measurements
in Sections~\ref{sec:firstorder} and~\ref{sec:loss} also
cross-check samples against independent references: brute-force
enumeration, exact rational midpoint recomputation, and a second
certified schedule.

The forest measurements of Sections~\ref{sec:firstorder}
and~\ref{sec:loss} use the following:
\begin{itemize}
\item The stacked fold (Section~\ref{sec:scalar}) underlies every
certified CPU kernel, for first order and for pairs.
\item The positive evaluation and the a posteriori certificate
(Section~\ref{sec:certificate}) produce every radius, with underflow
events charged.
\item The f32 and f32x GPU rungs and the f64 CPU fallback of the
precision ladder (Figure~\ref{fig:streamstrap}) are used by the Metal
arms.
\item The truncation bound \eqref{eq:bernstein-order-radius} drives
the Fej\'er order ladders.
\item Midpoint recovery (Section~\ref{sec:midpoint}) is the last rung
of the loss ladder.
\end{itemize}
The a priori budget (Section~\ref{sec:precision}), subtree pruning, the f16 and
narrower rungs, and StreamPass (Section~\ref{sec:streampass}) appear
only in the single-tree studies or not at all.
Figures~\ref{fig:ladders-first} and~\ref{fig:ladders-loss} show the ladders as measured
and how many decisions each rung released.

\FloatBarrier
\section{First-order attribution: measurements}
\label{sec:firstorder}

The first-order game is linear in the leaves. A query costs about
$\sum_T L_Tq_T$ node evaluations, one fold per tree at its own order
$q_T=\lceil d_T/2\rceil$, and no leaves are paired. The memory--time
trade-offs of the squared loss (Section~\ref{sec:loss}) therefore have
little to act on here. The subset table of Section~\ref{sec:subsettable}
removes an $L^2$ pairing that first order game does not have, and expanding
each leaf into its $2^{|J_\ell|}$ subsets would only add work. What
remains is how to fold a forest whose trees need different orders, how
much the certificate costs, and where a GPU pays.

\subsection{Kernels for a forest}

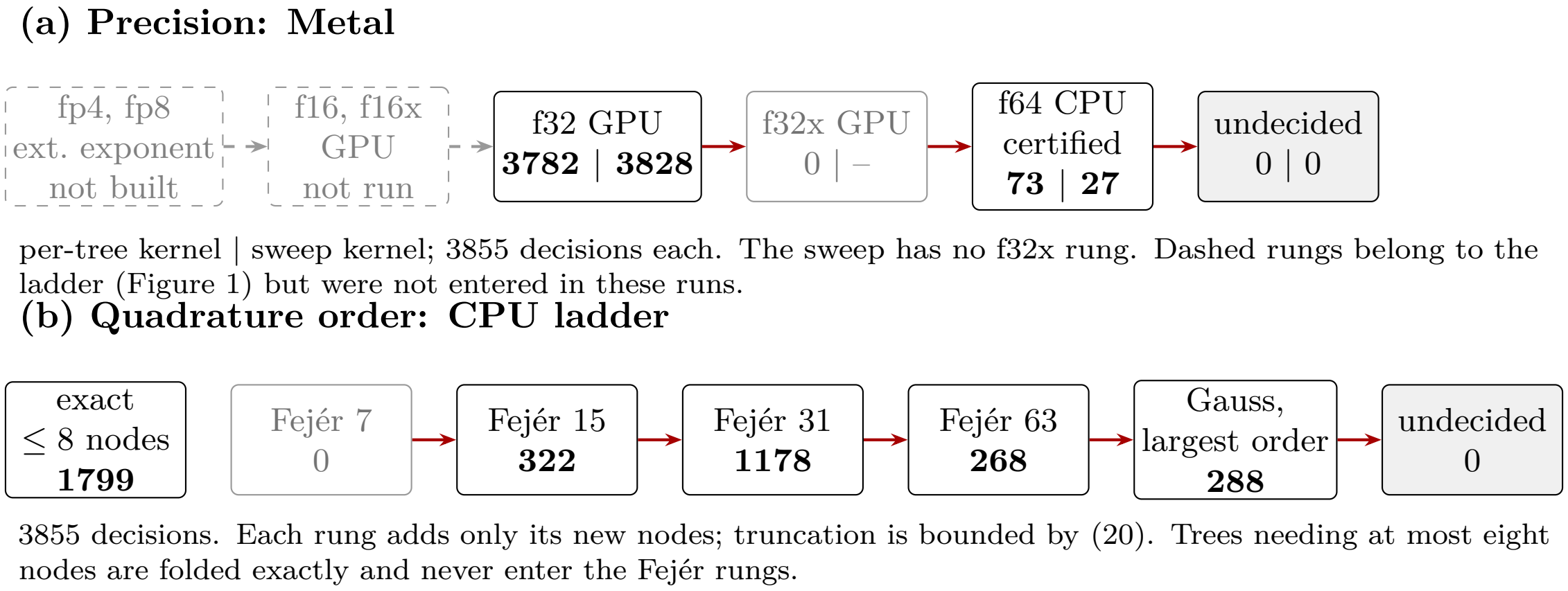
\begin{figure}[tbp]
\centering
\begin{tikzpicture}[
  font=\footnotesize,
  rung/.style={draw, rounded corners=2pt, minimum width=1.72cm,
               minimum height=1.05cm, align=center, fill=white, inner sep=2pt},
  zero/.style={rung, draw=black!40, text=black!55},
  stop/.style={rung, fill=black!6},
  esc/.style={-{Stealth[length=1.6mm]}, thick, red!65!black},
  hdr/.style={font=\small\bfseries, anchor=south west},
]
\node[hdr] at (0,0.85) {(a) Precision: Metal};
\node[rung, anchor=west, dashed, draw=black!40, text=black!50] (a0) at (0,0) {fp4, fp8\\ext.\ exponent\\not built};
\node[rung, right=0.42cm of a0, dashed, draw=black!40, text=black!50] (a00) {f16, f16x\\GPU\\not run};
\node[rung, right=0.42cm of a00] (a1) {f32 GPU\\\textbf{3782 $\mid$ 3828}};
\node[zero, right=0.42cm of a1] (a2) {f32x GPU\\0 $\mid$ --};
\node[rung, right=0.42cm of a2] (a3) {f64 CPU\\certified\\\textbf{73 $\mid$ 27}};
\node[stop, right=0.42cm of a3] (a4) {undecided\\0 $\mid$ 0};
\foreach \x/\y in {a1/a2,a2/a3,a3/a4} \draw[esc] (\x) -- (\y);
\foreach \x/\y in {a0/a00,a00/a1} \draw[esc, dashed, draw=black!40] (\x) -- (\y);
\node[anchor=north west, font=\scriptsize, text width=14.6cm] at (0,-0.72)
  {per-tree kernel $\mid$ sweep kernel; 3855 decisions each. The sweep has no f32x rung. Dashed rungs belong to the ladder
  (Figure~\ref{fig:streamstrap}) but were not entered in these runs.};
\node[hdr] at (0,-1.95) {(b) Quadrature order: CPU ladder};
\node[rung, anchor=west] (b0) at (0,-2.8) {exact\\$\le8$ nodes\\\textbf{1799}};
\node[zero, right=0.42cm of b0] (b1) {Fej\'er 7\\0};
\node[rung, right=0.42cm of b1] (b2) {Fej\'er 15\\\textbf{322}};
\node[rung, right=0.42cm of b2] (b3) {Fej\'er 31\\\textbf{1178}};
\node[rung, right=0.42cm of b3] (b4) {Fej\'er 63\\\textbf{268}};
\node[rung, right=0.42cm of b4] (b5) {Gauss,\\largest order\\\textbf{288}};
\node[stop, right=0.42cm of b5] (b6) {undecided\\0};
\foreach \x/\y in {b1/b2,b2/b3,b3/b4,b4/b5,b5/b6} \draw[esc] (\x) -- (\y);
\node[anchor=north west, font=\scriptsize, text width=14.6cm] at (0,-3.45)
  {3855 decisions. Each rung adds only its new nodes; truncation is bounded by
  \eqref{eq:bernstein-order-radius}. Trees needing at most eight nodes are folded exactly and never enter the Fej\'er rungs.};
\end{tikzpicture}
\caption{The first-order ladders as measured on the M3 Pro. Each box is a
rung, and each red arrow is the path taken by a query that fails its
certificate or range check there. Bold counts are decisions released at
a rung, and grey rungs released none. Every query in these runs was
certified on some rung. On the underflow chain of
Section~\ref{sec:underflow}, the certified first-order kernel fell
through to undecided.}
\label{fig:ladders-first}
\end{figure}

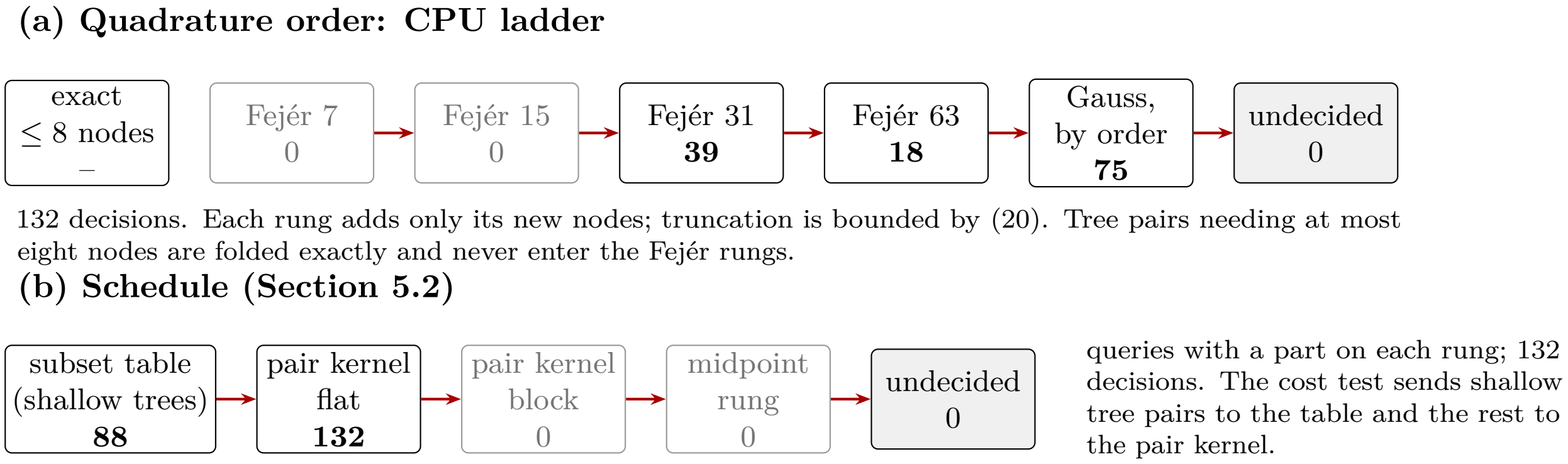
\begin{figure}[tbp]
\centering
\begin{tikzpicture}[
  font=\footnotesize,
  rung/.style={draw, rounded corners=2pt, minimum width=1.72cm,
               minimum height=1.05cm, align=center, fill=white, inner sep=2pt},
  zero/.style={rung, draw=black!40, text=black!55},
  stop/.style={rung, fill=black!6},
  esc/.style={-{Stealth[length=1.6mm]}, thick, red!65!black},
  hdr/.style={font=\small\bfseries, anchor=south west},
]
\node[hdr] at (0,0.85) {(a) Quadrature order: CPU ladder};
\node[rung, anchor=west] (b0) at (0,0) {exact\\$\le8$ nodes\\--};
\node[zero, right=0.42cm of b0] (b1) {Fej\'er 7\\0};
\node[zero, right=0.42cm of b1] (b2) {Fej\'er 15\\0};
\node[rung, right=0.42cm of b2] (b3) {Fej\'er 31\\\textbf{39}};
\node[rung, right=0.42cm of b3] (b4) {Fej\'er 63\\\textbf{18}};
\node[rung, right=0.42cm of b4] (b5) {Gauss,\\by order\\\textbf{75}};
\node[stop, right=0.42cm of b5] (b6) {undecided\\0};
\foreach \x/\y in {b1/b2,b2/b3,b3/b4,b4/b5,b5/b6} \draw[esc] (\x) -- (\y);
\node[anchor=north west, font=\scriptsize, text width=14.6cm] at (0,-0.65)
  {132 decisions. Each rung adds only its new nodes; truncation is bounded by
  \eqref{eq:bernstein-order-radius}. Tree pairs needing at most eight nodes are folded exactly and never enter the Fej\'er rungs.};
\node[hdr] at (0,-1.95) {(b) Schedule (Section~\ref{sec:scheduleladder})};
\node[rung, anchor=west] (c1) at (0,-2.8) {subset table\\(shallow trees)\\\textbf{88}};
\node[rung, right=0.42cm of c1] (c2) {pair kernel\\flat\\\textbf{132}};
\node[zero, right=0.42cm of c2] (c3) {pair kernel\\block\\0};
\node[zero, right=0.42cm of c3] (c4) {midpoint\\rung\\0};
\node[stop, right=0.42cm of c4] (c5) {undecided\\0};
\foreach \x/\y in {c1/c2,c2/c3,c3/c4,c4/c5} \draw[esc] (\x) -- (\y);
\node[anchor=west, text width=5.0cm, font=\scriptsize] at ([xshift=4mm]c5.east)
  {queries with a part on each rung; 132 decisions. The cost test sends shallow tree pairs to the table and the rest to the pair kernel.};
\end{tikzpicture}
\caption{The squared-loss ladders as measured on the M3 Pro, drawn as in
Figure~\ref{fig:ladders-first}. Every query in these runs was certified
on some rung. Forcing every loss group onto the midpoint rung kept all
test forests certified.}
\label{fig:ladders-loss}
\end{figure}

The certified CPU kernel (\texttt{rust-certified}) folds the whole
forest at one rule, the largest degree-matched order required by any
tree. A forest of shallow trees and a few chains therefore pays the
chains' order on every tree. \texttt{rust-certified-grouped} instead folds each tree at
its own order, with trees of one order together, as
\texttt{shapiq-grouped} and the ladder do; the two are otherwise the
same kernel. Each kernel is the stacked fold of Section~\ref{sec:scalar},
evaluated positively as in Section~\ref{sec:certificate}, with
quadrature nodes in SIMD lanes: each lane follows a different node
through the same traversal, two in NEON, four in AVX2 and eight in
AVX-512. Range handling is decided per edge, not per element. A setup
pass bounds every edge's factor and ratio over the rule. Each prefix
ratio is a M\"obius function of $t$, so its extremes lie at the
smallest and largest nodes. During the fold, an edge whose bounds rule
out underflow runs a plain loop. Any other edge runs a loop that prunes
values below the normal range, counts them as events and charges them.
An edge whose constants cannot be bounded sends the query to the
earlier block kernel. The ladder (\texttt{rust-ladder}) folds trees
that need at most eight nodes exactly. It evaluates the remaining trees
at nested Fej\'er rules of 7, 15, 31 and 63 nodes, bounds their
truncation by \eqref{eq:bernstein-order-radius}, and accepts at the
first rung that certifies the decision, or else finishes at Gauss
(Figure~\ref{fig:ladders-first}b).

For comparison, \texttt{shapiq-native} is the C++ kernel of
shapiq~1.9.0, given the same rule file at one degree-matched order for
the whole forest. \texttt{shapiq-grouped} is the same kernel with our
grouping by order. \texttt{rust-port} is shapiq's algorithm transcribed
to Rust, values only, which separates the language from the algorithm.

Two GPU kernels use wgpu on Metal. Both certify on the host and send
rejected queries to the certified CPU kernel. \texttt{metal-certified}
gives each thread a query, a tree and a block of quadrature nodes, with
per-feature state arrays, trying f32 first and then the extended-range
f32x. \texttt{metal-sweep} is built for deep trees and keeps a few
words of state per thread for one query, tree and node. Whether an
edge is hot or cold becomes a per-node lookup: each node stores the
query bit that all same-feature edges on its path require. A down pass,
lighter child first, computes path masses with a stack of at most
$\log_2$ of the tree size. An up pass over a fixed heavier-first
post-order sums subtrees and forms the edge contributions with a stack
of the same size. Underflow is pruned and charged in f32 as on the CPU.
Each thread still writes a vector of $M$ partial attributions that the
host reads back and sums.

\subsection{Forest measurements}
\label{sec:firstorder-forests}

Table~\ref{tab:first-order-forest} reports 50-tree forests on the M3 Pro
at 256 queries per batch, with 11 NEON workers or Metal. The forests
are 50 balanced depth-ten trees, 50 chains of 128 splits, and 45
balanced trees with five chains, each at 16 to 128 features. Each entry
is the median of ten steady trials after a warm-up, with model setup
excluded. The five certified methods certified all 19{,}275 decisions
across both batch sizes. Of these, 100 went from the GPU to the CPU
fallback. No decision disagreed with the f64 reference, and 750
exact-rational query checks passed. The values of shapiq and of the
port agreed with the reference to $3.1\times10^{-14}$. The ladder's
lower-order answers differed from it by up to $2.4\times10^{-9}$, which
was within their certified radii. No product left the normal range in shapiq or in our kernels, and
both underflow counters stayed at zero, so these timings are not
affected by underflow.

\begin{table}[tbp]
\centering
\footnotesize
\setlength{\tabcolsep}{4pt}
\renewcommand{\arraystretch}{1.08}
\caption{First-order attribution on 50-tree forests: milliseconds per
batch of 256 queries on an Apple M3 Pro, median of ten trials. The
first five columns are certified; the last three return values only.
Bold marks the fastest method in each row, and underlining marks the
fastest certified method when it is not the fastest overall. Rust and
shapiq used 11 NEON workers.}
\label{tab:first-order-forest}
\begin{tabular}{@{}lrrrrrrrrr@{}}
\toprule
& & \multicolumn{5}{c}{Certified} & \multicolumn{3}{c}{Values only} \\
\cmidrule(lr){3-7}\cmidrule(l){8-10}
Forest & $F$ & Rust & \shortstack{Rust\\grouped} & Ladder & \shortstack{Metal\\sweep} & Metal & shapiq & \shortstack{shapiq\\grouped} & \shortstack{Rust\\port} \\
\midrule
Balanced & 16 & 267.7 & 265.0 & 262.1 & \textbf{59.1} & 157.7 & 102.0 & 106.5 & 86.1 \\
         & 32 & 261.2 & 256.5 & 251.6 & \textbf{77.9} & 249.2 & 96.7 & 92.6 & 82.3 \\
         & 64 & 261.8 & 262.6 & 258.3 & \underline{148.1} & 360.5 & 91.9 & 87.4 & \textbf{77.0} \\
         & 96 & 265.6 & 265.8 & 261.1 & \underline{233.5} & 618.1 & 91.0 & 90.5 & \textbf{75.3} \\
         & 128 & 266.6 & 264.9 & \underline{257.7} & 292.2 & 644.5 & 90.2 & 89.4 & \textbf{72.6} \\
\addlinespace
Chains   & 16 & \underline{17.5} & 18.5 & 18.1 & 19.7 & 35.8 & 12.1 & 12.1 & \textbf{10.1} \\
         & 32 & \underline{22.0} & 22.3 & 75.7 & 55.9 & 95.1 & 15.2 & 15.2 & \textbf{13.5} \\
         & 64 & 32.5 & \underline{31.3} & 125.0 & 206.6 & 347.1 & 24.1 & 23.6 & \textbf{21.8} \\
         & 96 & 44.3 & \underline{43.7} & 139.6 & 543.4 & 665.9 & 30.6 & 30.1 & \textbf{28.1} \\
         & 128 & 57.0 & \underline{56.6} & 224.6 & 1087 & 922.7 & 38.2 & 37.8 & \textbf{35.7} \\
\addlinespace
Mixed    & 16 & 137.0 & 224.8 & 234.4 & \textbf{72.2} & 246.2 & 86.1 & 93.4 & 73.0 \\
         & 32 & \underline{153.4} & 226.7 & 241.3 & 175.3 & 731.7 & 99.5 & 85.6 & \textbf{84.8} \\
         & 64 & \underline{220.4} & 229.7 & 242.5 & 469.6 & 1783 & 149.0 & \textbf{85.9} & 135.0 \\
         & 96 & 289.9 & \underline{239.2} & 247.0 & 1815 & 3360 & 196.2 & \textbf{83.2} & 189.8 \\
         & 128 & 336.1 & \underline{233.8} & 248.4 & 3199 & 6662 & 252.2 & \textbf{81.7} & 236.2 \\
\bottomrule
\end{tabular}
\end{table}

\paragraph{Where Metal pays.}
The sweep kernel was the fastest method of all on the balanced forests
at 16 and 32 features, at $0.58$ and $0.81$ times shapiq's time, and on
the mixed forest at 16 features. Beyond that, the CPU won every row. The sweep's time grew with
the feature count even on balanced trees, whose work per query does
not: every thread writes and the host reads an $M$-entry vector. The
per-tree kernel with per-feature arrays was slower still on the mixed
forests and on chains below 128 features, up to $6.7$\,s per batch. With a single query, both GPU
methods were slower than the best certified CPU method and slower than
shapiq in all 15 cases. Certification on the GPU worked: all but
100 of 7{,}710 decisions were released on the device, and the rest fell
back to the certified CPU rung. When the GPU is the faster device is a
separate question, and on these forests the answer was mostly no.
The Metal certificates hold under hypotheses (H1)--(H4) of
Theorem~\ref{thm:certificate}; the harness does not check (H4), and
WGSL leaves the result of a runtime overflow indeterminate. 

\paragraph{The cost of certification on the CPU.}
The certified kernel and the same kernel returning values only took
nearly the same time, within 14\% in every row. The certificate itself
is therefore cheap. The certified Rust kernel was 1.3 to $1.6\times$
slower than shapiq on chains and mixed forests. On the balanced forests
it was 2.6 to $3.0\times$ slower, a cost of the flat traversal layout on
1024-leaf trees at five nodes, not of certification. Transcribing
shapiq's algorithm to Rust made it 3 to 24\% faster than its C++
original. Grouping trees by order helped wherever a forest mixed short
and long paths. On the mixed forests at 64 to 128 features it cut
shapiq's time by $1.7$ to $3.1\times$. 
For first order, certification costs little. The large gains over the
state of the art are in squared loss (Section~\ref{sec:loss}).

\paragraph{The ladder.}
Trees that need at most eight nodes go straight to their exact rule,
so the ladder matched full order on the balanced forests. On the mixed
forests at 96 and 128 features it took $0.85$ and $0.74$ times the
forest-wide certified kernel's time at 256 queries and $0.52$ and
$0.44$ times with a single query. On the chains it was 3.2 to
$3.9\times$ slower than full order at 32 features and above. All
trees there are deep, every query passes through the Fej\'er rungs, and
several nested walks cost more than one walk at the Gauss order. Like
the loss ladder, it decides per query.

\paragraph{Xeon replication.}
Table~\ref{tab:xeon-first} uses the same 128-feature fixtures as the M3
run, verified by fixture hashes. At 256 queries on the mixed forest,
grouping cut certified Rust's batch time from 810.3 to 471.7\,ms.
The ladder took 489.2\,ms. At one query, the corresponding times
were 13.69, 6.46 and 8.56\,ms. On this Xeon run, grouping accounts for
the observed improvement over the forest-wide rule. All 54 method
rows passed their audits, and the three certified arms released every
one of their 2{,}313 decisions.

\begin{table}[tbp]
\centering
\footnotesize
\setlength{\tabcolsep}{4pt}
\caption{Xeon Platinum 8573C replication on the 128-feature,
50-tree forests. Entries give median steady-state milliseconds per
batch over three trials. The single-query runs use one worker and the
256-query runs use nine. The Rust arms use four f64 lanes on the balanced
forest and eight on the chain and mixed forests.}
\label{tab:xeon-first}
\begin{tabular}{@{}lrrrrrr@{}}
\toprule
 & & \multicolumn{3}{c}{Certified Rust} & \multicolumn{2}{c}{Values only} \\
\cmidrule(lr){3-5}\cmidrule(l){6-7}
Forest & Queries & Forest-wide & Grouped & Ladder & Rust grouped & shapiq grouped \\
\midrule
Balanced & 1 & 8.17 & 8.24 & 7.62 & 7.85 & 3.65 \\
 & 256 & 498.4 & 492.1 & 490.5 & 475.0 & 266.3 \\
Chains & 1 & 1.82 & 1.86 & 14.37 & 1.83 & 1.21 \\
 & 256 & 113.0 & 121.4 & 682.9 & 109.0 & 66.5 \\
Mixed & 1 & 13.69 & 6.46 & 8.56 & 7.52 & 3.42 \\
 & 256 & 810.3 & 471.7 & 489.2 & 448.6 & 202.2 \\
\bottomrule
\end{tabular}
\end{table}

\FloatBarrier
\section{Squared loss: measurements}
\label{sec:loss}

\subsection{Forests}
\label{sec:forestloss}

\paragraph{Q-SHAP on the forest.}
For comparison we lifted the per-pair Q-SHAP kernel, unchanged, to the
same forest game. This is the roots-of-unity contraction of
\eqref{eq:roots-to-gl} with its SIMD packing of roots into vector
lanes. Each leaf pair, within and across trees, is evaluated on its
own at $s$ roots of unity, where $s$ is the pair's union size. This is
the formula's own minimum, exact in exact arithmetic, with no order to
choose. Nothing is folded across pairs, and work items are
(query, outer tree) pairs taken by workers from a shared counter. Its
rounding error grows exponentially with the union size, as explained
in Section~\ref{sec:rootsprelim}.

\paragraph{Forest measurements.}
Table~\ref{tab:forest-loss} reports ten-tree forests on the M3 Pro
with 11 NEON workers and 11 queries per batch, one query per worker.
The forests are ten balanced depth-ten trees, ten 128-split chains,
and eight such balanced trees with two chains, each at 32, 64, 96 and
128 features. Times run from process launch to exit and include
reading the rules and building the table. Every certified schedule
certified all 11 decisions in every case, with no hard failures, no
table fallbacks and no midpoint rescues. Brute force does not reach
these feature counts, so the certified schedules were checked against
each other. Every coordinate interval of the table and of the Fej\'er
ladder agreed with the corresponding interval of the pair kernel to
within the driver's tolerance, the sum of the two radii plus
$10^{-12}(1+|\phi|)$. The intervals also overlapped without that
tolerance: under the sum of the two radii alone, none of the 10{,}560
coordinates of the table or of the ladder was disjoint from the pair
kernel's. None of these schedules is independent of the others'
arithmetic. An independent
check in exact rational arithmetic (\texttt{loss-exact} profile) enumerates
all masks of ten-tree-or-smaller forests at ten features with chains of
64 splits cycling through the features, across and within trees. On six
trees and four queries per forest, every certified coordinate of the
pair kernel, the table and the ladder lay within its radius of the
exact value, and every pair of their intervals overlapped strictly.
On the M3 Pro, the largest absolute errors over the three schedules on
the balanced, chain and mixed forests were respectively
$(1.80,3.45,2.83)\times10^{-15}$. The same fixtures on the Xeon,
using two workers and AVX2, gave $(1.80,3.45,2.94)\times10^{-15}$.
All 360 coordinate checks on the Xeon were inside their certified
radii. A separate exact rational check used four stumps and one
32-split chain on 36 features. The loss ladder certified its query
at the seven-node Fej\'er rung, and all 36 exact coordinates lay
inside their reported intervals.
Q-SHAP values were checked against the pair kernel's certified
intervals, and a value is counted as outside when it differs by more
than twice the radius plus $10^{-12}(1+|\phi|)$.

\begin{table}[tbp]
\centering
\footnotesize
\setlength{\tabcolsep}{4pt}
\renewcommand{\arraystretch}{1.08}
\caption{The subset table is fastest on forests of shallow trees, and
Q-SHAP fails on deep ones. Wall seconds for one batch of 11 queries
on 11 NEON workers of an Apple M3 Pro, launch to exit. The table
column includes building the table. RSS is the table run's peak
resident memory; the pair kernel peaked at 7--21\,MB and Q-SHAP at
6--7\,MB. The last two columns compare Q-SHAP with the pair kernel's
certified values: the largest absolute difference, and the number of
the $11F$ values lying outside the certified intervals.}
\label{tab:forest-loss}
\begin{tabular}{@{}lrrrrrrrr@{}}
\toprule
& & \multicolumn{4}{c}{Wall seconds, 11 queries} & Table RSS & \multicolumn{2}{c}{Q-SHAP vs.\ certified} \\
\cmidrule(lr){3-6}\cmidrule(l){8-9}
Forest & $F$ & Pair kernel & Table & Fej\'er ladder & Q-SHAP & MB & Max diff. & Outside \\
\midrule
Balanced & 32 & 7.77 & \textbf{0.87} & 15.69 & 23.17 & 240 & $1.6\times10^{-12}$ & 0/352 \\
         & 64 & 7.95 & \textbf{1.27} & 15.73 & 32.05 & 522 & $6.9\times10^{-13}$ & 0/704 \\
         & 96 & 7.69 & \textbf{1.44} & 15.68 & 33.04 & 813 & $7.3\times10^{-13}$ & 0/1056 \\
         & 128 & 7.68 & \textbf{1.51} & 15.70 & 32.72 & 870 & $5.0\times10^{-13}$ & 0/1408 \\
\addlinespace
Chains   & 32 & \textbf{0.15} & 0.16 & 0.38 & 2.25 & 11 & $1.5\times10^{-11}$ & 1/352 \\
         & 64 & \textbf{0.24} & 0.25 & 0.38 & 6.02 & 14 & $4.8\times10^{-7}$ & 366/704 \\
         & 96 & \textbf{0.33} & 0.33 & 0.55 & 11.66 & 17 & $2.0\times10^{-4}$ & 1040/1056 \\
         & 128 & 0.47 & \textbf{0.44} & 0.62 & 16.36 & 19 & $25.7$ & 1408/1408 \\
\addlinespace
Mixed    & 32 & 5.45 & \textbf{1.02} & 16.39 & 20.62 & 218 & $3.9\times10^{-12}$ & 0/352 \\
         & 64 & 5.43 & \textbf{1.56} & 19.50 & 32.12 & 472 & $4.2\times10^{-8}$ & 73/704 \\
         & 96 & 5.72 & \textbf{1.99} & 20.88 & 42.52 & 759 & $2.5\times10^{-5}$ & 708/1056 \\
         & 128 & 6.03 & \textbf{2.37} & 25.96 & 46.32 & 789 & $1.46$ & 1405/1408 \\
\bottomrule
\end{tabular}
\end{table}

On the balanced forests the cost test placed every tree in the table.
The table was 5 to $9\times$ as fast as the pair kernel, at
240 to 870\,MB of peak memory against 7 to 8\,MB for the pair
kernel. Its time grew with
the feature count because fewer leaf subsets coincide when features
are spread more widely. On the chains the test chose no table, so the
table schedule ran the pair kernel, and the two columns differ only by
run-to-run variation. On the mixed forests it placed
the eight balanced trees in the table and left every pair involving a
chain to the pair kernel. That split was 2.5 to $5.3\times$ as fast as
the pair kernel alone.

The Fej\'er ladder did not pay on these forests. The balanced pairs
need ten nodes, so they all entered the Fej\'er passes, and the
7-node rung certified none of them. Every query then paid for that
rung and the full Gauss pass, about twice the pair kernel's time.
On the chains the 31- and 63-node rungs certified every query at 64
and 128 features. However, three or four nested walks cost more than
one Gauss walk at 16 to 64 nodes, and the ladder stayed about 1.3 to
$2.5\times$ slower. It decides per query and retires no pairs
(Section~\ref{sec:scheduleladder}), so it could pay only where the Gauss order is much larger
than the rung that certifies the decision.

On the balanced forests, where its values were correct, Q-SHAP was
3.0 to $4.3\times$ slower than the pair kernel and 22 to $27\times$
slower than the table. Its errors grew with the union size of the
pairs, as Section~\ref{sec:rootsprelim} explains. On the chains the unions reach $\min(F,128)$
features. At 64 features about half of its values fell outside the
certified intervals, at 96 nearly all did, and at 128 its largest
error was 25.7. At 32 features one value of 352 fell outside, by
$1.5\times10^{-11}$. On the mixed forests the chain pairs alone
produced 73 to 1405 wrong values. On the balanced forests, where pairs
reach at most 20 features, every value lay inside the intervals.

\paragraph{Xeon replication.}
We reran the three 128-feature loss fixtures on the Xeon Platinum 8573C
with the same fixture hashes and 11 queries on nine workers. Every
certified schedule released all 11 decisions on each forest. The table
and ladder intervals overlapped the pair kernel's in every coordinate
using the radii alone. The subset table was $4.25\times$ as fast as
the pair kernel on balanced trees and $3.21\times$ as fast on the mixed
forest. The table runs used 431 and 357\,MB of peak RSS, respectively,
against about 19\,MB for the pair kernel. On the chain forest, the cost
test assigned every pair to the pair kernel. The lifted roots kernel
again exceeded the comparison threshold on every chain coordinate.

\begin{table}[tbp]
\centering
\footnotesize
\setlength{\tabcolsep}{5pt}
\caption{Xeon replication on 128-feature, ten-tree forests. Each timing
is wall seconds for one fresh process with 11 queries and nine workers.
The pair kernel uses AVX2 on balanced trees and AVX-512 on chains and the
mixed forest. The table and ladder use AVX2 and the roots kernel uses
AVX-512. The final columns give the roots kernel's maximum absolute
difference from the pair kernel and the count exceeding the comparison
threshold used in Table~\ref{tab:forest-loss}.}
\label{tab:xeon-loss}
\begin{tabular}{@{}lrrrrrr@{}}
\toprule
Forest & Pair kernel & Table & Fej\'er ladder & Q-SHAP & Max. difference & Outside \\
\midrule
Balanced & 31.09 & 7.31 & 59.76 & 57.96 & $5.0\times 10^{-13}$ & 0/1408 \\
Chains & 1.32 & 1.26 & 1.92 & 18.53 & $25.56$ & 1408/1408 \\
Mixed & 28.27 & 8.80 & 85.29 & 55.28 & $1.47$ & 1403/1408 \\
\bottomrule
\end{tabular}
\end{table}

\paragraph{The shared table and the midpoint rung.}
On 50 balanced trees at 64 features and one query on the M3 Pro, the
per-worker table layout used one worker and took 2.63\,s. The shared
layout put all 11 cores on the query and took 0.72\,s, $3.7\times$ as
fast, with bitwise identical output. It held one 119\,MB table and a
323\,MB index, where eleven per-worker tables would hold 1.31\,GB.
Forcing every tree-pair group through the midpoint rung kept all test
forests certified. On five 128-split chains at 256 features, one query
on one M3 Pro core took 1.37\,s on the midpoint rung, against 0.11\,s
for the pair kernel, with radius $9\times10^{-13}$ and agreement to
$10^{-15}$.

\subsection{Lower order and pruning on chains}
\label{sec:loss-chainsweep}

The single-tree chains below are the evidence for pruning, the third
kind of rung of Section~\ref{sec:cpu-streamstrap}, and for the adaptive
worker policy of Section~\ref{sec:ladder}. The forest measurements above
do not use either.

We compared the two adaptive methods with certified full-order f64
on 15 depth--feature settings and ten tree seeds, with matched
batches of 128 and 4{,}096 queries. All timings include the decision
test. The original full-order baseline tests decisions serially
after collecting the parallel CPU outputs. In the adaptive arms
each worker tests its own output as it runs. All three methods certified
19{,}156 of 19{,}200 decisions at batch size 128 and 612{,}521 of
614{,}400 at batch size 4{,}096. Every accepted result was also
checked against the full-order f64 run. The accepted intervals
overlapped the reference intervals, and all jointly certified signs
and top-four memberships agreed. The same unresolved cases occurred
at full order. The sweep used no exact-rational samples. Separate reruns of the 128-split, 128-feature chain used exact
rational arithmetic on two sampled queries for each of two
tree seeds. All accepted intervals and decisions on those
samples passed. The interval certificate tests the specified
decision, rather than equality of all attribution digits.

\begin{table}[tbp]
\centering
\small
\caption{Pruning removes most of the pair-node work for squared
loss on chains. The CPU baseline is certified, degree-matched f64.
The table gives medians over 150 matched cases per batch size.
Speedup is certified full-order time divided by adaptive time, and
work removed is the share of full-order leaf--node work that the
adaptive method avoided. Larger is better in every column. Work includes the rejected attempts
and their retries.}
\label{tab:cpu-streamstrap-chain}
\begin{tabular}{@{}r l r r r@{}}
\toprule
Queries & Method & Speedup over full order & Faster cases & Work removed \\
\midrule
128 & Lower order & $1.15\times$ & 103/150 & 12.1\% \\
128 & Prune subtrees & \textbf{1.82}$\times$ & 141/150 & \textbf{58.1\%} \\
4{,}096 & Lower order & $1.13\times$ & 108/150 & 10.7\% \\
4{,}096 & Prune subtrees & \textbf{2.17}$\times$ & 141/150 & \textbf{64.3\%} \\
\bottomrule
\end{tabular}
\end{table}

Pruning removes work most directly when the prefix probability of
a long chain becomes small. The larger batches give each worker
more queries over which to adjust its starting budget. In this
sweep the pruning retry rate fell from 20.1\% to 16.5\% as batch
size rose. For first-order TreeSHAP, the same two certificates apply to a
single traversal. There is less baseline work to remove, and
subtree selection still costs time.

\subsection{Folded device reduction}
\label{sec:loss-pairpass}

StreamPass (Section~\ref{sec:streampass}) was measured with PairPass on one tree. For the depth-eight, 16-feature fixture with 250 live leaves,
128 queries and 32 outer leaves per slice, the buffer layouts give
8{,}320{,}000 bytes of unfolded readback and 34{,}816 bytes of folded
readback. The corresponding partial, total, and staging allocations
are 16{,}640{,}000 and 1{,}134{,}592 bytes, excluding model storage.
In two runs of that fixture on the M3 Pro, folded and unfolded
PairPass took 79.5 and 80.0 ms, respectively.
Folded PairPass certified 127 queries on the device and the remaining
one on the CPU. All 128 decisions agreed with the f64 reference and
all four exact-rational checks passed. The measured reduction is in
memory and readback.

\FloatBarrier
\section{Discussion}
\label{sec:discussion}

Four- and eight-bit inference is coming to systems that can act on
their own outputs. When an explanation is used to choose an action,
its arithmetic needs to support the comparison that determines the
choice. Model storage, working precision, and reported precision can
be chosen separately. The ladder lets a deployment change the working
arithmetic while keeping the explanation game and the decision rule
fixed.

A new rung needs error bounds for the operations it performs, including
their accumulation order, and range checks that rule out overflow on retained computations and
account for terms lost to underflow, even on hardware that silently
flushes subnormals
(Section~\ref{sec:certificate}). It needs enough exponent range for
the products it retains. An exponent carried separately, as in f16x
and f32x, is one way to provide it. On the chain of
Section~\ref{sec:underflow}, the attributions are normal doubles even
though the path products underflow. The range of the final answer
therefore says little about the range needed to compute it.

Before deployment, Theorem~\ref{prop:guardbits} gives a sufficient
working precision from the size of the coded tree and the desired
accuracy. For the four-bit model example in
Section~\ref{sec:precision}, eight working significand bits give two
bits of normalized arithmetic accuracy for a tree of depth at most
four and at most 16 leaves, given exact decoding and sufficient exponent 
range. During inference, the certificate tests whether the computed
bounds settle the particular decision. The probe estimates whether
trying that rung first saves work. Our forest runs used f32 and f32x
on the GPU and f64 on the CPU. We leave measurements of the 4- and
8-bit rungs to concrete deployments, where the model, device arithmetic,
and decision margins determine how often those rungs certify.

The current ladders escalate whole queries. Bounds for individual
trees or tree pairs could let some groups finish early while others
are refined. A CPU rung with an extended exponent could retry queries
such as the underflow chain without the current range limitation. On
the GPU, we still read back first-order partial vectors and leave
forest squared loss to the CPU. A device loss or a pass that exceeds
its work bound should also trigger CPU replay. Finally, a portable GPU
certificate needs an accumulation budget that covers permitted
reassociation. The current certificate assumes the written order of
sums (Section~\ref{sec:certificate}).

The eight-node XGBoost rule has a degree guarantee. Beyond it, the
deep-chain example evaluates a different functional
(Section~\ref{sec:fixedquadrature}). The roots-of-unity formula is
exact in exact arithmetic, yet cancellation produces large errors on
the long chains (Section~\ref{sec:rootsprelim}). On the underflow chain,
shapiq's zeros pass an absolute efficiency check. Our kernel returns
the same numerical vector with bounds that leave the decision
undecided. For the dispatch agent in the introduction, that distinction
determines whether the explanation supports sending the robot at all.
\FloatBarrier

\bibliography{who_explains}
\end{document}